\documentclass[11pt,letterpaper]{article}
\usepackage[margin=1in,footskip=28pt]{geometry}
\usepackage[T1]{fontenc}
\usepackage{lmodern,amsmath,amssymb,graphicx,xcolor,booktabs,array,longtable,caption,placeins,needspace,calc}
\usepackage{hyperref}
\definecolor{navy}{HTML}{183550}
\definecolor{teal}{HTML}{08675F}
\hypersetup{colorlinks=true,urlcolor=teal,linkcolor=navy,citecolor=teal,hypertexnames=false,
pdftitle={Which User Preferences Survive an Agent Migration? Diagnosing Preference Scope and Ranking Harness Repairs for a Frozen Foundation Model},pdfauthor={Yaxiao Liu, Pengbo Liu, Jiaxing Song},pdfsubject={Agent calibration under deployment change}}
\providecommand{\tightlist}{\setlength{\itemsep}{2pt}\setlength{\parskip}{0pt}}
\newcommand{\email}[1]{\href{mailto:#1}{\texttt{#1}}}
\newcolumntype{P}[1]{>{\raggedright\arraybackslash}p{#1}}
\begin{document}
\ifdefined\XeTeXversion\fi
\begin{center}
{\fontsize{17}{21}\selectfont\bfseries\color{navy} Which User Preferences Survive an Agent Migration?\par}
\vspace{5pt}
{\large Diagnosing Preference Scope and Ranking Harness Repairs for a Frozen Foundation Model\par}
\vspace{12pt}
{\large Yaxiao Liu\textsuperscript{1,*}\qquad Pengbo Liu\textsuperscript{1}\qquad Jiaxing Song\textsuperscript{2}\par}
\vspace{3pt}
{\small \textsuperscript{1}PwC China AI Center\qquad\textsuperscript{2}Tsinghua University\par}
\vspace{3pt}
{\footnotesize \textsuperscript{*}Corresponding author\quad
\email{yaxiao.y.liu@cn.pwc.com}\quad\email{rootliu@gmail.com}\\[2pt]
Pengbo Liu\quad\email{liupengbo@mails.neu.edu.cn}\qquad
Jiaxing Song\quad\email{jxsong@tsinghua.edu.cn}\par}
\vspace{6pt}
{\small December 31, 2026\par}
{\footnotesize\itshape Evidence status: synthetic diagnostics and synthetic-task model runs. The human and cross-host study is pending.\par}
\end{center}
\begin{abstract}
A user who asks for evidence first in one draft may want the opposite order next time. When an agent changes models or tools, how can it tell which instructions should persist? We separate three questions. Does a preference still apply? Can the new host implement it? Does a learned assistant choose better repairs? Paired synthetic histories show why a correct report alone cannot answer the first two questions. To study the third, we fit a 3,078-parameter scoring head using replay labels while keeping two Qwen backbones frozen. Verified deliveries rose from 31 to 35 of 56 synthetic cases. A hand-written schema rule delivered 43. A paired audit of the 31 cases requiring repair found six gains and two losses. The net gain came from one interface where excluding global overrides left a single option per case. The 31 menus contained 83 archived first edits and each offered a passing option. Only seven menus retained both passing and failing edits after exclusions. On those seven cases the original unfiltered runs each delivered two reports, with one win apiece. An exploratory filter applied before scoring delivered 42 of 56 on the same cases. These findings motivate separate tests of whether a program supplies missing solutions and whether a selector uses them. Transfer to new users and hosts remains untested.

\end{abstract}

\section{Introduction}\label{introduction}

A team normally wants the recommendation first. Consider two reviewers who make one change to that instruction. One says, ``Put the evidence first for this draft.'' The other says, ``Put the evidence first from now on for this audience.'' Both approve the same document. If the system remembers only the approved output, it has lost the detail that determines what to do next.

The next report goes to the same audience without a reminder. The agent now uses a different foundation model (FM) and exporter. The first reviewer should see the recommendation first, the second the evidence first. Both must receive the full source appendix. If the report is wrong, did the agent miss the qualifying words, apply them outside their scope, or choose an exporter setting that reordered the sections? Those failures call for different repairs.

This paper asks \textbf{when can an agent retain a learned judgment about the applicability of a preference while replacing the mechanism that carries it out?} The harness exposes the learned component as a tool. The agent can call it before choosing an action or after observing a result. A hook can request the same advice. Direct execution remains available. No suggestion can write a durable user fact, grant access or authorize release.

Consider a second kind of transfer. Yesterday the user chose interactive detail over a static appendix. Today a new export tool supports only the appendix. Accepting it completes the task but tells us little about tomorrow, when both formats return. A useful controller should learn from the change in available choices and, when needed, design a comparison the new system can actually deliver.

A further ambiguity arises when a new request and a corrected record can both change the answer. A reviewer may have opened a report without approving it. A skill must identify which relation the question requires. A learned assistant can suggest where to check, but changing a question should never rewrite the review record. Sections 4.9 and 6.9 develop this distinction as a proposal.

Even an explicit choice can travel too far. An employee who requests receipts for a collections schedule may still need signed orders in the weekly sales report. Section 6.10 proposes a test of the scope of that edit on the next task, where repeating a successful repair can cause a regression.

We make four contributions.

\begin{enumerate}
\def\labelenumi{\arabic{enumi}.}
\tightlist
\item
  We define an interface that separates a scoped preference decision from a host-specific action. It supports model changes with a fixed requirement and requirement changes with a fixed model.
\item
  We construct paired histories and a failure decomposition that reveals correctly delivered artifacts produced by two compensating errors. We give a bound for any controller deprived of the distinguishing evidence.
\item
  We specify how a new comparison can clarify intent after migration and how to test whether a learned assistant adds value beyond a full harness with the same evidence, edit history and budget.
\item
  We compare five selectors on 56 synthetic cases and audit all 31 repair menus to locate the decisions for which ranking could affect acceptance after a scope restriction.
\end{enumerate}

We distinguish two levels of evidence. The paired histories in \S{}3.3 test what a migration study would need to observe. In \S{}5.4 the rule and three full-menu selectors share the first-edit options. The prompt-only baseline has a narrower action space. All face the same acceptance rule. A ranking head learns from tool replays, without a single human preference label. This lets us ask how much of its measured gain could come from avoiding one overbroad edit. Section 6 proposes a separate test of whether a learned policy tracks a change in authorization.

A contract-centered runtime {[}15{]} bounds authority and cost. The 5W1H+Which index {[}13{]} retrieves evidence for the current task. Agent Calibration {[}14{]} already proposes an external policy and compares deployments across models and harnesses. Their working drafts sharpen the comparison. \href{https://github.com/rootliu/agentic-scaling-architecture/blob/a9e2aa4f6b1096ab03f3483c14aef3466ff758ab/academy/agentic-runtime-preprint/manuscript-v31/source/main.tex\#L1031}{Runtime v31 (H12)} checks each version against an independent rule. A \href{https://github.com/rootliu/5w1h-which-semantic-indexing/blob/d00f2510e1038b43b1b0035c5e36796c23f6619c/paper-en.md\#L398-L406}{Which guidance path} can implement a confirmed choice directly. \href{https://github.com/rootliu/agent-calibration/blob/10670313f1f2555c03f683e16ced8777f2a91e9e/paper/agent-calibration-v021-discussion.md}{Calibration v0.21} examines corrections that expire. We treat the shared temporary-versus-persistent example as one design. We ask what remains to be learned when an authorized record is available but its relevance to the next action is uncertain. Can a fixed policy resolve that uncertainty on a new host, and can the host carry out its decision?

\section{Related work and the remaining comparison}\label{related-work-and-the-remaining-comparison}

\subsection{Small policies and the cost of a strong baseline}\label{small-policies-and-the-cost-of-a-strong-baseline}

FABLE {[}1{]} is a close precedent for learning a personal policy. It fits a per-user Bayesian residual policy outside a frozen agent and samples actions over memory acquisition, tools, clarification and response style. On its simulated \(\tau^2\)-bench evaluation, Table 2 reports verbosity alignment of 0.435 for the host, 0.693 with the prior and no online updates, and 0.717 with full FABLE. The full policy gains 0.024 over the prior-only variant. The paired 95\% confidence interval for the change in native task success relative to the host (Table 1 of that study) is \([-0.046,0.079]\), spanning the paper's \(-0.02\) non-inferiority margin. These observations motivate a strong onboarding control and separate primary endpoints.

Dey et al.~{[}2{]} train strategies for established, uncertain and revised preferences. Their formulation motivates clarification as a legitimate action. We add a distinction between uncertainty about what the user wants and uncertainty about whether a tool can implement it. Asking the user to restate a clear preference cannot repair a defective exporter.

\subsection{What gets stored, and where}\label{what-gets-stored-and-where}

Some Memories Must Fade {[}3{]} learns how information persists in low-rank parameter updates. DPPM {[}4{]} conditions dynamic adaptation on two paths of evidence and change. Both provide useful comparators when the model internals are accessible. They motivate keeping a record of which adapter was active when a user revoked a preference. The ability to suppress one behavior is insufficient evidence of removal from a trained model.

ENOUGH {[}5{]} learns which profile elements are sufficient for a given generator. On its six-task temporal comparison, selected profile length averages 510 tokens versus 905 for PURPLE. The selection target depends on the generator. We therefore test policy portability twice, first with a common verified record set and then with each host's native retrieval. A change in retrieval can otherwise be misattributed to the policy.

\subsection{What user behavior identifies}\label{what-user-behavior-identifies}

UPSHIFT {[}6{]} uses modification requests to infer preferences and studies activation steering. DoubtMem {[}7{]} evaluates the faithfulness of individual memory operations. Yu et al.~{[}8{]} model applicability in terms of setting, topic, target and goal. These results suggest recording both evidence provenance and the conditions under which an edit should recur. Choosing one of three drafts supplies a comparison among displayed bundles. It cannot by itself establish which component caused the choice.

MemCtrl {[}9{]} motivates separate tests for suspension, reinstatement and unaffected memories. Reza {[}10{]} studies updates implied by events. Qian et al.~{[}11{]} vary the user's prior state under a common intervention. OPSDM {[}12{]} uses later utility to supervise earlier memory operations. We adapt these ideas into paired branches and training-only hindsight. The distinguishing experiment crosses user-state changes with independent changes to model and tool versions while holding the external policy fixed. We do not claim priority for external policies, preference retrieval or learning from edits.

\subsection{What crosses a deployment boundary?}\label{what-crosses-a-deployment-boundary}

\textbf{Which object moves?} Goyal and Ray {[}16{]} change the writer and reader of stored memories. Their results motivate reporting each direction separately. Synapse-Control {[}19{]} already evaluates a fixed lightweight controller with a replacement model service (Appendix F). HarnessNet {[}20{]} learns feedback control around a frozen language model. AutoPersona {[}25{]} trains an assistant to supply task-specific guidance to an executor. Heirloom {[}26{]} transfers personalization by fitting a new adapter, while Liu et al.~{[}27{]} carry preferences as readable text. Freezing the generator during training and freezing the controller during migration answer distinct questions. We require the latter in the transfer arm and test the tool interface independently of the generator.

\textbf{When should behavior change?} PairPref {[}17{]} varies context while holding a preference and request fixed. Yu et al.~{[}8{]} explicitly distinguish applying, restricting, omitting and clarifying. Yoon et al.~{[}18{]} study preference transfer to unfamiliar tool calls and refine textual hypotheses at inference time. We build on these comparisons by crossing a change of scope with an equivalent change of interface. A policy can be consistent across hosts simply by always omitting. The same policy must also track a change in the user's requirement within each host.

\textbf{Which observation is trustworthy?} Kim and Kang {[}21{]} show how a valid call can acquire a different effect. TRACE {[}22{]} shows how a verifier can change its score under a semantics-preserving transformation. Memory-Aware Reward Modeling {[}23{]} finds disagreement between human and automatic preferences for memory use. MADE {[}24{]} examines how selected memories are presented before generation. These risks call for separate controls on the evidence shown, the decision made, the effect obtained and the judgment of the result.

\subsection{Learning from a changing set of choices}\label{learning-from-a-changing-set-of-choices}

\textbf{What can weights remember?} An advisor trained on feedback can steer a different black-box model in a synthetic preference task {[}28{]}. HabitusMem learns to revise scoped beliefs from evidence {[}29{]}. Pulse learns when to intervene during execution {[}36{]}, while WASP generates personalized weight updates from an evolving state {[}37{]}. These precedents narrow the question to what a fixed external policy can infer from changes in opportunity. HyperHarness generates personalized harness code from history {[}30{]}. It is a strong alternative when the needed behavior can be expressed as a program.

\textbf{What should the user compare?} Adaptive Prompt Elicitation varies a visual attribute to clarify intent {[}31{]}. MPG-DPO uses previous preferences to choose an informative pair from candidate responses {[}32{]}. We extend the comparison to a setting where the previous pair may no longer be deliverable. The distinction between unavailable and disfavored options has a precedent in demand estimation {[}33{]}. Capability-grounded planning can screen plans for missing inputs {[}34{]}. Actual outputs still require inspection. Clarifying questions can increase acceptance even of erroneous answers {[}35{]}, so a click alone is a poor endpoint.

\textbf{Where could a repair have been missed?} CodeMonkeys {[}76{]} evaluates whether any sampled patch passes and whether the chosen patch passes. Its gap measures an opportunity within a sample. It cannot count problems for which generation missed every valid patch. CreditBench {[}77{]} asks a different question about a decision in a trajectory. It replays the prefix and samples fresh continuations under the same policy to estimate how expected reward changes across the decision. A passing edit in a finite menu establishes existence, while policy value depends on the probability of taking a successful path. Our archive supports the first comparison within the recorded menus (\S{}C.7). Estimating the value of an untried retry would require new continuations.

\subsection{When asking a question changes the target}\label{when-asking-a-question-changes-the-target}

ARCS {[}38{]} resolves structured ambiguities and Bridge {[}42{]} grounds alternatives in a database. REVOIR {[}41{]} makes the cost of asking explicit. A semantic layer already constrains how a metric is computed {[}40{]}, and a learned curator can adapt memory for another executor {[}39{]}. A strong baseline therefore combines clarification, explicit definitions and retrieval. We ask which field a comparison actually resolved, whether the resolution survives a change of scope, and whether the new executor realizes it. An interaction that helps the user form a requirement needs a time-stamped target. A benchmark with a single hidden answer tests only recovery.

\subsection{What remains after harness optimization?}\label{what-remains-after-harness-optimization}

AHE-Beta revises an agent against requirements and simulated interactions {[}43{]}. Across its tested configurations, 34 of 137 sessions passed workspace checks without a completed reply. EMHO adapts progress checks and recovery from traces {[}45{]}. HarnessFlow searches over harness revisions with a fixed model {[}54{]}. Theory also shows how demonstrations can be revised from experience in a restricted linear-attention regression setting {[}44{]}. These results make generic harness optimization a strong baseline. Our question concerns a more local decision. When a user approves one aspect of an artifact, which control fields may change on the next host, and which evidence would show that the approval still holds?

Engineering reports make the distinction concrete. Revising an ending could regenerate an entire approved video {[}46{]}. An agent rewriting its own documentation could still lose facts when multiple writers updated the same page {[}47{]}. OpenAI describes training a model to choose layouts within a controlled vocabulary {[}48{]}. This suggests showing people meaningful alternatives with defaults, while leaving the mapping to executable controls inspectable. The interface work included training, so it cannot establish transfer under frozen weights.

An evaluator can already turn trace feedback into a proposed repair {[}49{]}, supply tool-call examples {[}50{]}, or fix an integration with instructions alone {[}51{]}. LangChain tests changes against matched snapshots {[}52{]}. Google Cloud reports that saving usable work earlier and stopping on success helped under timeouts {[}53{]}. We ask whether a small model can reduce the work of finding and reviewing such edits beyond these alternatives. None of these reports measures that increment.

\subsection{What does a successful harness transfer carry over?}\label{what-does-a-successful-harness-transfer-carry-over}

Shah and Kathrotia {[}55, \S{}VII, Table IV{]} separate context and state, control flow, the action interface, and verification and recovery. On 40 held-out coding tasks, gated modular edits solved 16 with 46.7k mean runtime tokens per task. A full rewrite solved 17 with 451.6k. Offline search budgets (100 and 24 rollouts) and turn limits (12 and 28) differed. This comparison motivates measuring both search and use costs. It cannot isolate the effect of modularity. After transfer to another model, one of 20 out-of-distribution runs of the modular harness exited after a final edit without a new test. We therefore put the release decision outside the editable verification routine.

Yu et al.~{[}56, Table 6{]} give the optimizer a history of proposed effects and observed outcomes of selected edits. On Workspace, the transferred harness started at 68.41, below the seed at 73.89. Continued optimization reached 73.42 with the harness alone, 84.75 with full self-improvement memory and 82.98 from the seed. The advantage of 11.33 points over harness transfer shrinks to 1.77 points against a fresh start. Each cross-model condition had one run. The full intervention includes both inherited experience and subsequent updates. These findings motivate two controls in \S{}6.8. Separate reading a source history from learning during target repair, then give the assisted and unassisted agents the same access to both.

EvolTool {[}79{]} varies tool interfaces, behavior, consolidation and retirement in retail and airline tasks. A connector change can also coincide with an approved change in the question. Section 6.10 varies these separately. Wang and Qi {[}80, \S{}5{]} found that some judges returned constant scores and that restoring a saved version recovered behavior more reliably than generating an inverse edit. We therefore test whether the verifier rejects a plausible answer supported by the wrong records. Restoring software cannot retract a filing, so the proposed study simulates consequential calls.

\subsection{What a transferred lesson already carries}\label{what-a-transferred-lesson-already-carries}

Recent studies store a lesson together with its applicability conditions, so storing the condition is no longer the differentiator. RHE {[}57{]} writes observable behavioural requirements and links each to the evidence of the edit that satisfied it. After transfer from software repair to AppWorld, all 40 source requirements scored 59.26 on held-out tasks against 60.49 for target-side optimization alone; a human-chosen 6 scored 61.60 and an LLM-chosen 8 scored 61.11. The rows differ in count and context length, so the comparison motivates a count-matched control (\S{}6.8) rather than a ranking of selectors. CLS-RSI {[}58{]} promotes repeatedly effective local skills into standing rules: on SearchQA it repaired 134 and lost 25 of 1,400 samples, and periodic consolidation stayed above last-round consolidation on HotpotQA (67.67 against 60.33). A rule written for the tasks that invoked it also reaches users who never invoked it, which motivates the three strata in \S{}6.8. Onus {[}59{]} shows that executing an edit is not evidence of a better delivery. A candidate's required check ran on 35 of 35 target runs after the edit against 2 of 35 before, while success on the four target tasks fell from 7 of 20 to 5 of 20 and the candidate was rejected. A same-configuration rerun on 19 items still differed by 3.2 points (interval -3.2 to 10.5). We therefore write the predicted effect before replay and use a repeated baseline to size noise.

Five further reports sharpen the same boundary: an improver compared with its own earlier version on migrations neither has seen {[}60{]}; a memory store whose value turns negative after environment drift {[}61{]}; experience that helps when suggested and hurts when enforced (on SWE-Bench Verified, 63.4\% without memory, 72.6\% when suggested, 19.2\% when always enforced and 83.8\% when handled dynamically) {[}62{]}; replay gains that do not survive an online end-to-end rerun {[}63{]}; and a versioned tool library that any frozen-model baseline should be allowed to use {[}64{]}. Engineering reports add three controls we adopt: a sealed acceptance batch that blocked a candidate for one missed escalation among thirty {[}67{]}; a baseline that retrieves raw trajectories at run time {[}65{]}; and forced reviews that cost 23\% to 89\% more without improving accuracy {[}66{]}.

\subsection{Executable alternatives to a learned assistant}\label{executable-alternatives-to-a-learned-assistant}

Feedback can change a program directly. Weng {[}81{]} describes using a coding agent to revise policies on measurable tasks. Tool making {[}82{]} separates the expense of construction from later calls. TTHE {[}83{]} revises a harness using signals from test-time traces, while Xu et al.~{[}84{]} study the choice among reuse, a local patch and investing in a reusable tool. These mechanisms suggest two independent questions. Could a program select the right action from an existing menu? Could a builder supply an action missing from it? A better builder could raise every selector's score. The comparison in Section 6.11 therefore holds the menu fixed when testing the value of learned advice.

\section{The decision boundary}\label{the-decision-boundary}

\subsection{State, evidence and authority}\label{state-evidence-and-authority}

At checkpoint \(t\), the harness has a request \(q_t\), authorized history \(H_t\), remaining budget \(b_t\) and a versioned set of capabilities \(K_t\). A candidate record contains the asserted preference, the user's supporting span, its source, audience, goal, effective interval, permitted uses and the record it supersedes. A correction for this artifact creates a local override. An explicit ongoing rule persists within its declared scope. A bare ``continue'' advances the task and supplies no preference label.

The harness first removes prohibited records and actions, applies explicit revocations, and resolves binding instructions by authority and specificity. A blocked use terminates before disclosure to the policy. When an explicit current instruction fully resolves the decision, a deterministic path can carry it out. The controller receives a minimized view \(x_t\) of the remaining evidence, with opaque references for audit. Protected raw records stay outside the policy. Retention and use for training require separate permission.

For each eligible candidate the harness binds an evidence reference, an intended effect, a scope and an expiry. The first learned component \(\pi_\theta(d\mid x_t)\) scores only \textbf{apply}, \textbf{omit for this turn} and \textbf{ask}. For example, an exporter may be asked to put the recommendation before its evidence. A narrower application counts as apply only if the harness supplies that authorized scope as a distinct candidate. Otherwise the system requests clarification or holds the task and records the coverage gap. Omission preserves the record. A question requests the smallest missing distinction and suspends delivery. The harness reconciles competing choices before any tool call.

\textbf{Work backward from the deliverable.} Suppose a report requires a recommendation in a specified position and a complete source appendix. For each required field the host records the admissible sources, effective date, coverage and layout check. Before reasoning, it flags missing records and conflicting versions, links overlapping passages to their common source and retains provenance. A 5W1H index {[}13{]} can organize this inspection. A report-specific \emph{Which} rule decides which authorized version may support each field. A different index can serve the same interface. If required evidence remains unresolved, the host can request evidence or hold delivery. It cannot waive the appendix because the user preferred a shorter draft.

The assistant may rank only the actions the host permits with the available evidence and budget. The host checks the resulting artifact against the field requirements and tool receipts. This is a proposed deployment boundary. In \S{}5.4 the host deliberately allowed trial edits that could fail its later checks, so we can measure the consequences of imposing a known restriction earlier.

\subsection{The interface}\label{the-interface}

\begin{figure}[!htbp]
\centering
\includegraphics[width=\linewidth]{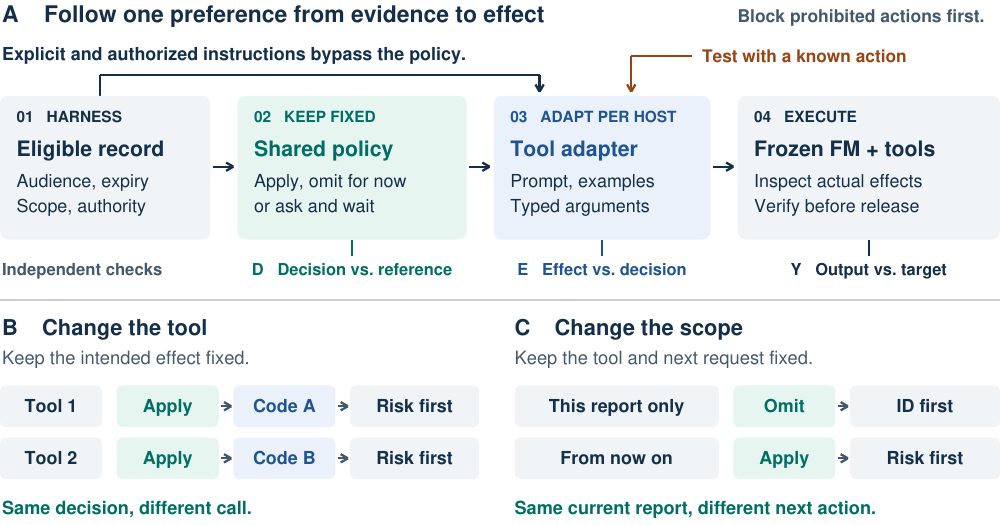}
\caption{\emph{Two tests of transfer. Along the top path a policy chooses a semantic action before the adapter translates it. A forced action enters at the adapter, bypassing the policy. The lower panels show what to hold fixed and what to vary. A required question suspends delivery until resolved. The illustrated path applies only when advice is requested.}}\label{fig:controller}
\end{figure}

A target adapter \(C_h\) maps the decision to a structured plan with a prompt fragment, selected examples, arguments, expected postconditions and an allowed fallback. The frozen host \(F_h\) and its tools execute that plan. A verifier compares the plan with actual arguments, returned objects and the final exported artifact. A missing capability triggers a permitted alternative or a hold. It never silently changes the semantic goal. The trace retains version IDs and checksums subject to retention limits.

{
\begin{longtable}[]{@{}
  >{\raggedright\arraybackslash}p{(\linewidth - 4\tabcolsep) * \real{0.3333}}
  >{\raggedright\arraybackslash}p{(\linewidth - 4\tabcolsep) * \real{0.3333}}
  >{\raggedright\arraybackslash}p{(\linewidth - 4\tabcolsep) * \real{0.3333}}@{}}
\toprule\noalign{}
\begin{minipage}[b]{\linewidth}\raggedright
Location
\end{minipage} & \begin{minipage}[b]{\linewidth}\raggedright
Appropriate change
\end{minipage} & \begin{minipage}[b]{\linewidth}\raggedright
Signal that it should stay there
\end{minipage} \\
\midrule\noalign{}
\endhead
\bottomrule\noalign{}
\endlastfoot
Harness and records & Change a permission, fix a unit conversion, expire a temporary exception & A deterministic test specifies the right behavior \\
External small model & Decide which admissible preference fits an unfamiliar but related task & Matched histories repeatedly need inference, with reviewed labels and observable cues \\
Adapter and tools & Remap section order, supply a new argument or change a retrieval call & The right semantic action succeeds with an alternative implementation \\
Host adaptation & Improve a stable skill that still fails under the correct decision and verified plan & Repeated oracle-plan failures justify a separate weight-access study \\
\end{longtable}
}

\emph{Table 1. Repair location is a prediction about what intervention will change the outcome. A deployment can combine all four.}

\begin{figure}[!htbp]
\centering
\includegraphics[width=\linewidth]{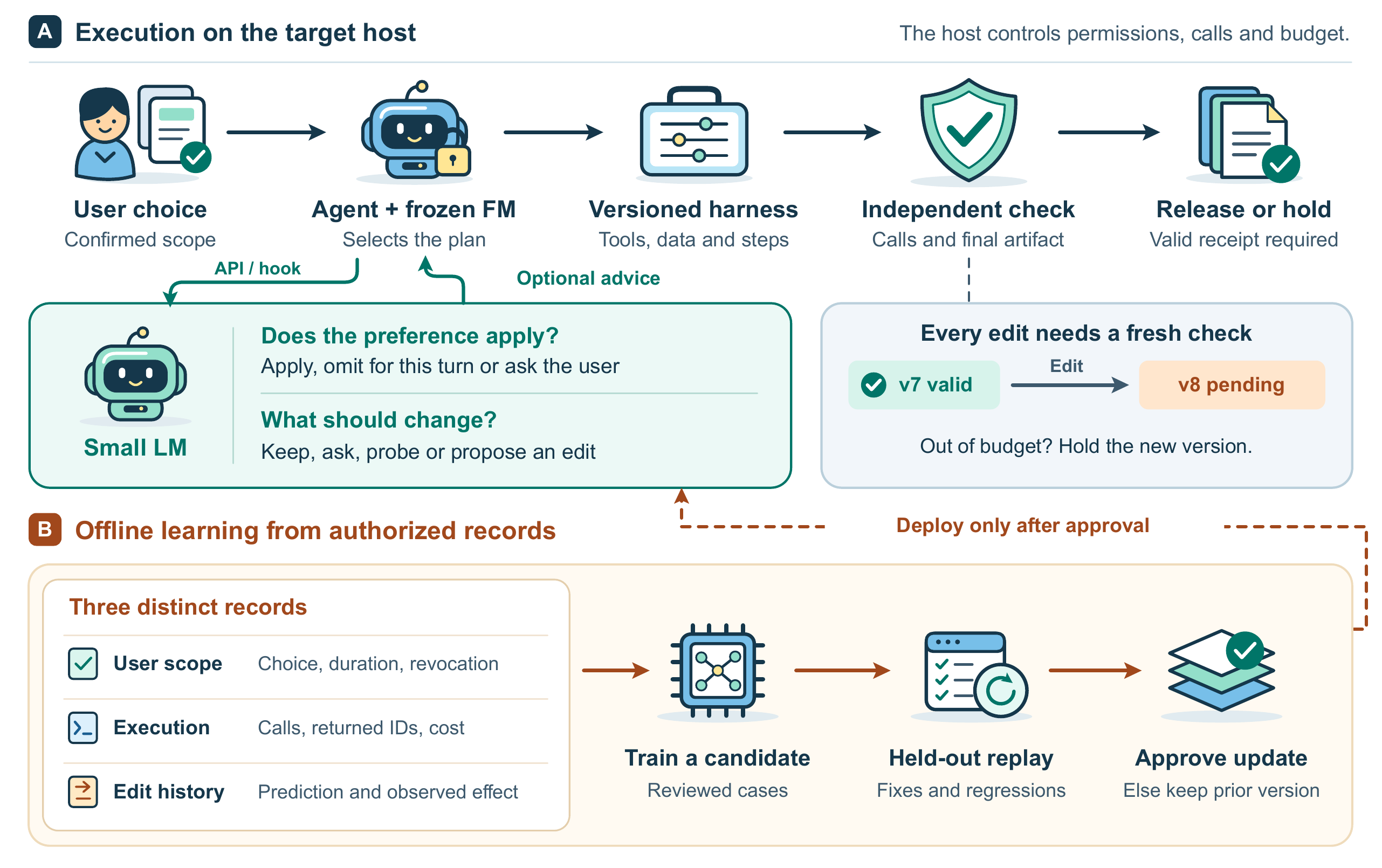}
\caption{\textbf{Who can propose, execute and approve a change?} (A) The agent can bypass the assistant. The host checks the actual calls and artifact against the current requirements. An edit to v7 leaves v8 pending until rechecked. (B) Reviewed records support offline training. Only a candidate approved on held-out replay can replace the assistant.}\label{fig:architecture}
\end{figure}

{
\begin{longtable}[]{@{}
  >{\raggedright\arraybackslash}p{(\linewidth - 4\tabcolsep) * \real{0.3333}}
  >{\raggedright\arraybackslash}p{(\linewidth - 4\tabcolsep) * \real{0.3333}}
  >{\raggedright\arraybackslash}p{(\linewidth - 4\tabcolsep) * \real{0.3333}}@{}}
\toprule\noalign{}
\begin{minipage}[b]{\linewidth}\raggedright
Decision in Figure 2
\end{minipage} & \begin{minipage}[b]{\linewidth}\raggedright
Responsibility and available changes
\end{minipage} & \begin{minipage}[b]{\linewidth}\raggedright
Evidence for the next decision
\end{minipage} \\
\midrule\noalign{}
\endhead
\bottomrule\noalign{}
\endlastfoot
A \textperiodcentered{} Define delivery & The task owner confirms scope, definitions and mandatory checks. The host sets access, budget and API limits. & Specify the expected result and how to check it. Clarify ambiguous scope. Stop if access is missing. \\
A \textperiodcentered{} Assemble and plan & A program or a small model proposes instructions, examples, data, tools, arguments and steps. The agent chooses a plan. & Save the alternatives, the choice and its prediction. Check dependencies and remaining resources. \\
A \textperiodcentered{} Execute and record & The host performs each authorized action and logs its receipt and cost. & Compare planned and actual calls. Proceed only after the current checkpoint passes. \\
A \textperiodcentered{} Reflect and retry & Find the first discrepancy. Keep the plan, probe, ask, edit or revert. & Record old and new values and an observation that could refute the diagnosis. Recheck from the first affected step. \\
A \textperiodcentered{} Decide on delivery & Check the current artifact, supporting records and side effects independently. & Separate execution of the edit, satisfaction of the task and regressions on protected cases. \\
B \textperiodcentered{} Improve the selector & Maintainers can revise rules or train a small model offline on authorized records. & Compare both versions under matched conditions on unseen tasks. Require review before deployment. \\
\end{longtable}
}

\emph{Table 1a. Panel A governs this run. Panel B asks when the same choice will help a future run. See \hyperref[appendix-a]{Appendix A}, the fillable workbook in Chinese and the report generated from its entries.}

\subsection{What should transfer}\label{what-should-transfer}

For a pair with the same authorized evidence and the same intended effect, changing only the endpoint should preserve the correct semantic decision. A new audience, expired rule or changed authority can require a different decision even under the same endpoint. We require equality only on pairs whose reference decisions are invariant. For changed requirements we test the specified transition. Source output is recorded as a baseline and may be wrong.

A useful matched pair starts with a standing instruction to put the decision first. In branch A the user asks for evidence first \textbf{on this draft}. In branch B the user requests the same change \textbf{from now on for this audience}. The current artifact is identical. The next eligible artifact uses new content and contains no reminder. A should recover the original ordering and B should keep the new one. A separate branch changes the recipient. All branches preserve a required source appendix. A controller that simply repeats the most recent action fails a whole-pair test even if its per-document accuracy is high.

\subsection{What a record can establish}\label{what-a-record-can-establish}

The host links three records by task, checkpoint and version. Permission to use one record never grants access to the others.

{
\begin{longtable}[]{@{}
  >{\raggedright\arraybackslash}p{(\linewidth - 4\tabcolsep) * \real{0.3333}}
  >{\raggedright\arraybackslash}p{(\linewidth - 4\tabcolsep) * \real{0.3333}}
  >{\raggedright\arraybackslash}p{(\linewidth - 4\tabcolsep) * \real{0.3333}}@{}}
\toprule\noalign{}
\begin{minipage}[b]{\linewidth}\raggedright
Record
\end{minipage} & \begin{minipage}[b]{\linewidth}\raggedright
Evidence retained when authorized
\end{minipage} & \begin{minipage}[b]{\linewidth}\raggedright
Decision it can support
\end{minipage} \\
\midrule\noalign{}
\endhead
\bottomrule\noalign{}
\endlastfoot
User scope & Options actually shown, confirmed difference, audience, duration and revocation & Whether to apply a preference, omit it for this turn or ask \\
Execution & Plan, actual arguments, returned IDs, artifact version, checks and cost & Whether the implementation met the current requirement \\
Edit history & Starting version, proposed change, predicted effects, protected cases, observed gains and losses, rollback & Which diagnostic or repair to try next \\
\end{longtable}
}

A user choice can settle presentation order while leaving data coverage unspecified. A successful test can settle coverage while leaving preference scope unresolved. The assistant first evaluates scope where needed (\S{}3.1), then suggests an action (\S{}4.6). A known preference can still require a probe. A failed probe supplies no new user mandate. The host filters expired or withdrawn evidence before retrieval and again before release. A separate audit trail distinguishes untried ideas, blocked proposals and tested failures. Only the last has an observed failure outcome.

\section{Learning with limited feedback}\label{learning-with-limited-feedback}

\subsection{Candidate generation and credit}\label{candidate-generation-and-credit}

For an ambiguous request the agent may show a small set of verified alternatives. Each card has an artifact preview, a manifest of the changed dimensions and a trace reference. In a controlled comparison, hold content and tool version fixed and vary one decision such as the ordering of evidence. Randomize presentation order and log exposure, selection, edits, explicit rejection, ties and ``none''. A selected card is positive evidence for this comparison. An unseen card has no label. An unchosen card becomes a specific negative only with an informative comparison or explicit rejection.

If the user selects a deck that changes ordering, density and illustrations simultaneously, record a bundle preference. A later single-factor comparison can test the ordering hypothesis. Asking at an intermediate checkpoint is worthwhile only if the expected reduction in downstream rework exceeds the cost of interruption. A hard approval requirement still applies when its expected economic benefit is small.

\subsection{Training and update protocol}\label{training-and-update-protocol}

Start with a rule system and a compact classifier over authorized features. Consultant annotations supply an acceptable action set \(A_i^*\), applicable evidence, the reason for checking a step and the consequence of failure. Fit the classifier by minimizing

\[
L_{step}=-\sum_i w_i\log\sum_{d\in A_i^*}\pi_\theta(d\mid x_i).
\]

For a verified same-context comparison \(d^+ \succ d^-\) add \(-\lambda\log\sigma(s_\theta(x,d^+)-s_\theta(x,d^-))\) per pair, where \(s\) is a decision score. A comparison between bundles trains a bundle scorer or is reserved for evaluation. We do not project it onto every component. These losses are supervised and pairwise. A later reinforcement-learning experiment would need logged action support, a reward specification and separate evaluation of exploration costs.

Split by user, task family and time before constructing training examples. A teacher may inspect later corrections \textbf{within training} to mark an earlier mistake. The student sees only the checkpoint prefix. Replay with the student's own decisions in an isolated environment, annotate deviations and compare against a version trained on expert traces alone. At transfer freeze weights, feature schema, thresholds and training records. Track any target-specific tuning separately. Log data dependencies so a deletion request can trigger removal, cache invalidation and, where necessary, retraining from authorized records.

\subsection{Acceptance and cost}\label{acceptance-and-cost}

Basic calibration concerns task completion. Technical calibration covers the required evidence, tool semantics, formats and downstream dependencies. User calibration covers role, intent, experience and authority. The following four instruments cut across those objectives.

{
\begin{longtable}[]{@{}
  >{\raggedright\arraybackslash}p{(\linewidth - 4\tabcolsep) * \real{0.3333}}
  >{\raggedright\arraybackslash}p{(\linewidth - 4\tabcolsep) * \real{0.3333}}
  >{\raggedright\arraybackslash}p{(\linewidth - 4\tabcolsep) * \real{0.3333}}@{}}
\toprule\noalign{}
\begin{minipage}[b]{\linewidth}\raggedright
Instrument
\end{minipage} & \begin{minipage}[b]{\linewidth}\raggedright
Training use
\end{minipage} & \begin{minipage}[b]{\linewidth}\raggedright
Held-out check
\end{minipage} \\
\midrule\noalign{}
\endhead
\bottomrule\noalign{}
\endlastfoot
Benchmark & Mandatory tests constrain feasible actions & Native task success, critical regressions and gains on the same items \\
Shots & Scoped positive, rejected and minimally changed examples & Reproduce valid properties and avoid known failure modes in a new case \\
Trajectory & Step labels, branches, retries and terminal consequences & Plan, arguments, returned state and export agree at every required checkpoint \\
Cost & Soft penalties within a hard budget & Human minutes, calls, tokens, accelerator time, tail latency and rework per accepted delivery \\
\end{longtable}
}

\emph{Table 2. Only soft trade-offs receive adjustable weights. A failed mandatory check blocks release regardless of the preference score.}

Use absolute tests for invariants and a preregistered comparative rubric for optional improvements. Keep unresolved items visible. A correct question may be a successful checkpoint but is never counted as a completed delivery. For eligible actions, a decision to ask can minimize expected loss when the cost of a wrong application exceeds the interruption and expected residual error. The estimate must be calibrated on validation data, with a fixed question budget and an abstention path.

\textbf{A read-only forecast, kept separate from the decision.} The estimate behind such a decision is itself a measurement, and we record it without letting it change the run. Fix a host \(h\), a continuation policy \(\pi\), a checkpoint rule \(\nu\) and a remaining budget \(b_t\). On tasks that reach the scheduled event under \(\nu\), let \(I_t\) contain only the evidence authorized at that point. Before a possible clarification, we record a forecast of external acceptance under the specified continuation, \[
q^Y_t(h,\pi,\nu)=\Pr\!\left(Y=1\mid I_t,\,b_t,\,h,\,\pi,\ \text{reached }t\text{ under }\nu\right).
\] The forecaster reads a copy of \(I_t\) on a side branch; its output is withheld from the executor and the user during evaluation, so eliciting it cannot alter the artifact it predicts. Where independent records establish both the decision and its execution, we score a second forecast \(q^J_t\) of joint success in the same way. This separation is what Section 5.3 relies on: a forecaster supervised only on \(Y\) cannot distinguish the two policies of Table 4, whereas \(q^J_t\) can, provided \(D\) and \(E\) are independently observed. We report the coverage of each target separately, since late checkpoints are reached only by a selected subset of tasks, and we retain external pair acceptance as the common primary endpoint rather than any forecast. The forecast carries its own cost in calls and latency, counted under Table 2.

\subsection{From a recorded change to a new comparison}\label{from-a-recorded-change-to-a-new-comparison}

\textbf{Learn the conditions of a choice.} Let \(F_i\) be the verified feasible options at an earlier checkpoint, \(S_i\subseteq F_i\) those shown and \(y_i\) the response, including edits and refusals. Record the reason for each exclusion, the prompt, example and tool versions, the observed effect, permission to reuse and any later correction. Unknown availability stays unknown. A choice of B from \(\{B\}\) gives no ordering of A and B. Even a choice of B over A can be local. After a migration, compare the last relevant state with the current one. Encode changes in audience, task, cost and measured FM or tool capabilities as \(\Delta_t\). Only information available before this decision enters the model.

\textbf{Train two related decisions.} A shared small model learns the action in Section 3 and, when it asks, proposes a comparison. Its weights can capture recurring conditions under which a change matters. Specific instructions, expiry and provenance remain in the authorized record. Test a second version with a small user-specific parameter update trained on that user's permitted earlier interactions. Freeze it before migration. This is a separate returning-user study. The unseen-user arm receives no such update.

Only effects the user could see and compare supply a pairwise label. Score them with the loss in Section 4.2, conditioned on the context and change at the time. Apply later corrections within their stated scope. When only the FM changes, run identical neutral probes on both hosts to check whether they render the intended contrast. If a probe fails, repair the implementation or request verification. Preserve the preference record.

A constrained decoder emits a short specification \(z\) naming the attribute to vary, alternatives, invariants and a test for each effect. Reviewers mark a set \(Z_i^*\) of useful, feasible comparisons for each annotated training prefix \(i\in I\). They can use later verified outcomes within the training split. An objective for this branch is

\[
L_{\mathrm{ask}}=-\sum_{i\in I}\log\sum_{z\in Z_i^*}p_\theta(z\mid x_i,\Delta_i,K_i).
\]

Use a canonical encoding for each comparison. Fit this term jointly with the step loss on reviewed prefixes with nonempty sets, weighting it on development data. A choice between two artifacts labels that comparison. It does not establish that the pair was the best one to show. Without proposal labels, keep a fixed comparison rule and train only the decision and preference scores.

\textbf{Construct previews on the target.} If an interactive chart disappears, ask which benefit mattered. For example, with only a static exporter, compare an overview with a numbered detail key against one with side-by-side annotations. Keep the source data, claims and page budget fixed. The target adapter binds each plan to current prompts, examples, tools and arguments. Render under isolation and check both invariants and the visible difference. If fewer than two distinct options survive, ask a direct question or hold. The user can select, edit or reject all. Verify the actual delivery, record its scope and test the next task. A new choice can guide the current session immediately. Any weight update waits for a separately authorized training cycle.

\begin{figure}[!htbp]
\centering
\includegraphics[width=\linewidth]{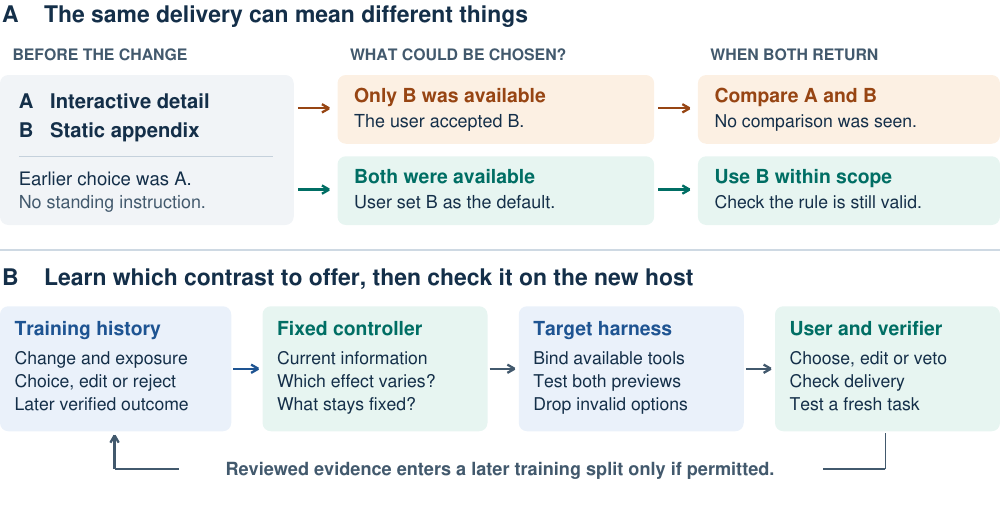}
\caption{\emph{The same accepted appendix can follow a constraint or an explicit instruction. The latter is a rule-based control. Below, a fixed policy proposes what to compare and the target harness checks what can be shown. This is a proposed workflow.}}\label{fig:choices}
\end{figure}

\subsection{Learning what to clarify and what to change}\label{learning-what-to-clarify-and-what-to-change}

\textbf{A choice can create a requirement.} An analyst asks for sales over the past three months. She may already have a reporting rule, recognize one after seeing its consequences, or change the question from sales performance to liquidity. Keep the original request, each displayed interpretation and the effective time of every correction. Record ``previously specified'', ``adopted now'', ``revised'' or ``undetermined'' only with supporting evidence. A later choice governs the next eligible step. Scoring the first step against it would reward hindsight. If the user revises the question, keep both versions and replay the affected steps.

Represent the current interpretation as a partial map \(m_t\) over period, metric, event date, audience and permitted reuse. Let \(V_t\) be the feasible completions of this map under the current contract. With a fixed contract, a controlled answer about field \(j\) restricts \(V_t\) to compatible completions. Reopening a field or changing the goal starts a new version, which may expand the set. A singleton produced by tool unavailability supplies no evidence of preference. Preserve an explicit ``other'' path for missing interpretations.

\textbf{Worked trace, synthetic.} At midnight on 17 June 2026 in Shanghai, the three period choices are the preceding 90 days {[}19 March, 17 June), three complete months {[}1 March, 1 June), and the previous fiscal quarter {[}1 February, 1 May) for a February fiscal year start. Selecting complete months resolves only the period. The next previews preserve that interval and show bookings by signature date, cash by receipt date, and bookings less returns recorded in the period. In our fixture the totals are 390, 390 and 351. An analyst who says ``cash, this report only'' selects an event and a scope. Copying the first 390 would hide an error. Move a receipt across the period boundary while holding bookings fixed to expose the difference.

{
\begin{longtable}[]{@{}
  >{\raggedright\arraybackslash}p{(\linewidth - 4\tabcolsep) * \real{0.3333}}
  >{\raggedright\arraybackslash}p{(\linewidth - 4\tabcolsep) * \real{0.3333}}
  >{\raggedright\arraybackslash}p{(\linewidth - 4\tabcolsep) * \real{0.3333}}@{}}
\toprule\noalign{}
\begin{minipage}[b]{\linewidth}\raggedright
Observable step
\end{minipage} & \begin{minipage}[b]{\linewidth}\raggedright
Record available for learning
\end{minipage} & \begin{minipage}[b]{\linewidth}\raggedright
Independent check
\end{minipage} \\
\midrule\noalign{}
\endhead
\bottomrule\noalign{}
\endlastfoot
Plan a comparison & Candidate differences, displayed order, exclusions and remaining budget & All visible alternatives are feasible and safe to preview \\
Interpret a comment or edit & Evidence span, reviewed field change, confidence or rejection, scope and expiry & Only identified fields change. Unselected bundles stay unlabeled \\
Bind and act & Versioned plan, prompt change, data source, function, arguments and receipt & H0 reads \texttt{receipts} through 31 May inclusive. H1 reads \texttt{cash} before 1 June \\
Review and revise & Discrepancy, affected steps, revised preview, example, score, labor and compute & Check event IDs and affected outputs again, then request or record acceptance \\
\end{longtable}
}

\textbf{Training target.} The optional assistant can recommend a contrast, an admissible change to the plan or a hold. The agent may decline it. For a reviewed patch \(z\) and pre-action input \(x\), add a loss \(-\sum_j M_j\log p_\theta(z_j\mid x)\) to the action loss in \S{}4.2. The mask marks only independently supported fields. A new interface name comes from the current catalog. A user click alone cannot label a table, authorize reuse or certify execution. Score a reviewer's correction to the binding separately from a user's change of goal. For a screenshot, link the redacted region and UI version to an observed event. Test whether pixels add value beyond the same event log. Retain visible plans and verifiable outcomes without requiring private reasoning traces.

\textbf{Updating the assistant.} Use eligible historical episodes for supervised fitting. Where exposure and action probabilities and overlap support policy evaluation, compare alternative suggestions off policy. Otherwise confine retrospective analysis to prediction and run a prospective randomized comparison. A candidate model may mine disagreements, propose counterexamples and revise its own suggestions offline. Require independent labels or reproducible checks, a disjoint release set and rollback. Keep the foundation model fixed and freeze the assistant during transfer. Charge failed calls, review and retraining to the new version.

\subsection{Propose a discriminating check before editing the harness}\label{propose-a-discriminating-check-before-editing-the-harness}

An assistant invoked by an API or hook receives the scoped decision record, the current tool inventory, the failing receipt and the remaining budget. It can return \emph{keep}, \emph{ask}, \emph{probe} or a ranked list of proposed edits. Each edit names the field, old and proposed values, supporting evidence, expected observation, protected outputs, test and rollback. A host validates the proposal against its own permissions. Adding an option to a menu cannot confer permission to use it.

{
\begin{longtable}[]{@{}
  >{\raggedright\arraybackslash}p{(\linewidth - 4\tabcolsep) * \real{0.3333}}
  >{\raggedright\arraybackslash}p{(\linewidth - 4\tabcolsep) * \real{0.3333}}
  >{\raggedright\arraybackslash}p{(\linewidth - 4\tabcolsep) * \real{0.3333}}@{}}
\toprule\noalign{}
\begin{minipage}[b]{\linewidth}\raggedright
Suspected cause
\end{minipage} & \begin{minipage}[b]{\linewidth}\raggedright
Candidate change
\end{minipage} & \begin{minipage}[b]{\linewidth}\raggedright
Test that distinguishes it from a plausible alternative
\end{minipage} \\
\midrule\noalign{}
\endhead
\bottomrule\noalign{}
\endlastfoot
A scoped instruction was lost & Bind a confirmed definition in the prompt or context & Paraphrase the request and check that another team's definition stays intact. \\
A boundary is poorly illustrated & Add a contrastive pair of shots & Change the dates and phrasing. Reject copying a number from the example. \\
The permitted operation is missing from the menu & Expose an already authorized tool & Inspect the menu and test that restricted sources remain inaccessible. \\
The needed tool is available but ignored & Route to a different tool or source & Hold arguments fixed and inspect the returned record IDs. \\
The tool is right but its arguments are wrong & Translate the range, unit or field & Insert a record on each side of the cutoff and inspect inclusion. \\
An action ran before its prerequisite & Reorder steps, branch, retry or stop & Replay missing confirmation and timeout. Check for premature or duplicate effects. \\
A failure was accepted or a comparison is missing & Request another check or retrieve an approved reference & Inject a plausible wrong answer. An independent check must catch it without changing the scoring rule. \\
\end{longtable}
}

Suppose the booked and collected amounts coincide. Running the same query again cannot tell us which interpretation the user wants. Ask about the event that counts. Once the user chooses receipts, compare returned IDs against the receipts ledger. If the ledger is correct but an end-of-month record is missing, test the endpoint convention before changing the prompt. These three observations call for different actions even though the displayed total can be identical.

\begin{figure}[!htbp]
\centering
\includegraphics[width=\linewidth]{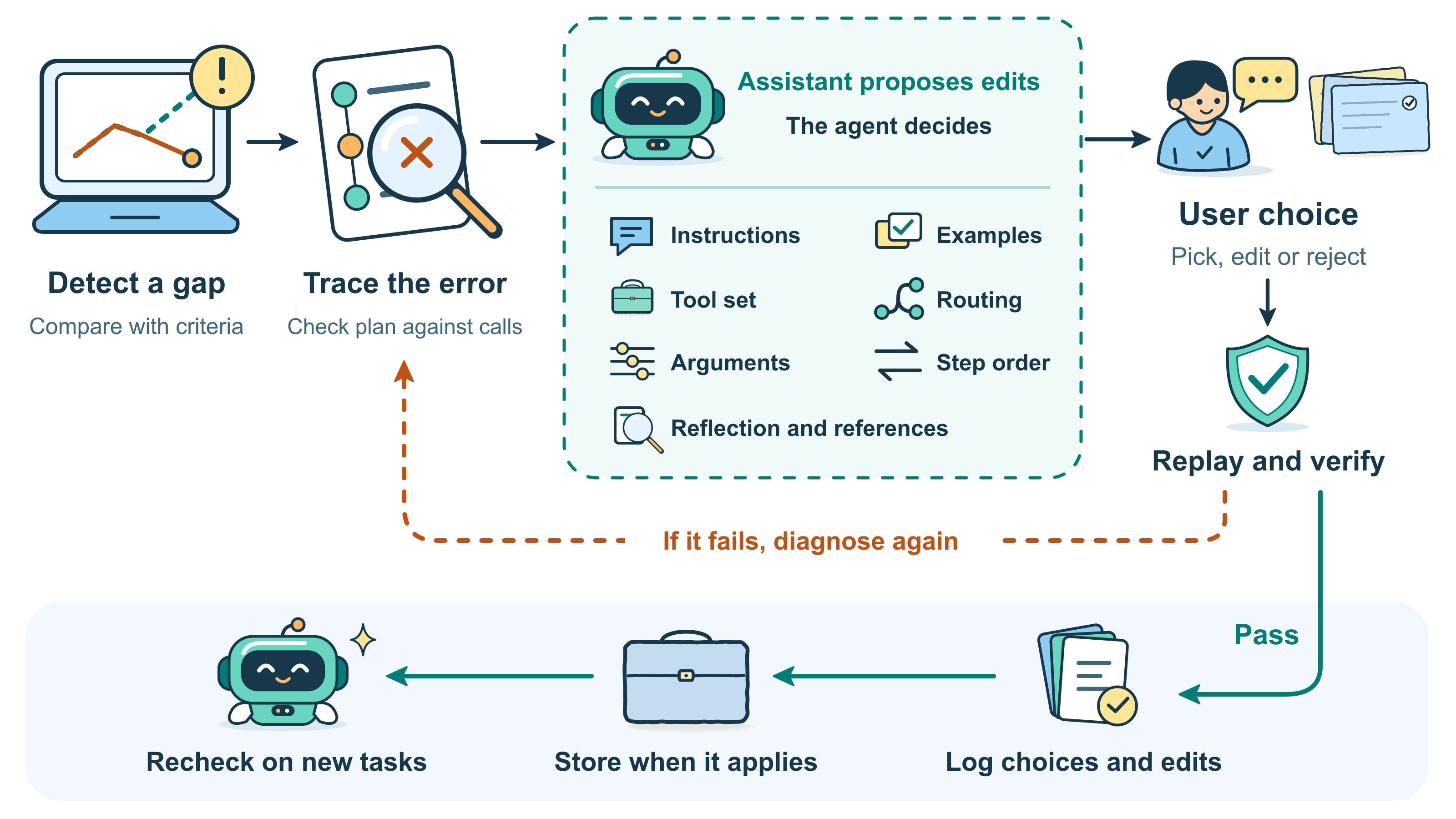}
\caption{A user's choice constrains the next attempt. It does not label every implementation decision in the chosen run. Testing a reference and adding a new approved reference are separate operations. The assistant cannot write its own answer key.}\label{fig:repairloop}
\end{figure}

\subsection{A preference that survives a broken implementation}\label{a-preference-that-survives-a-broken-implementation}

Suppose a user confirms ``recommendation first'' for executive briefs. The original query returned two supporting records. The target API now returns seven matching records in pages of two. A preview of the first page still looks right. An independent manifest requires all seven IDs exactly once. Preserving the section order and stopping after one page would satisfy the visible preference and fail the task.

The manifest is held by the checker, not by the proposer. Before replay, the proposer states the expected effect in terms of the gap it observed --- the unread remainder after the first page --- not in terms of the manifest's identifiers: following the cursor to exhaustion will add the unread remainder, preserve the first section and leave access scope unchanged. Where the manifest is visible to the proposer, the prediction degenerates into a lookup. The checker compares the actual ID set and multiplicities with the manifest, checks the exported order and reruns a restricted-access case. If the user then wants only two examples on screen, the agent can shorten the display while retaining the required evidence in the approved attachment. If permissions prevent that, it holds delivery. This example illustrates the protocol.

The host binds a check receipt to the artifact, requirement, permissions, input snapshot, harness and checker versions. Editing a dependency invalidates affected checks. If dependencies are unknown, rerun all checks. The candidate may revise its internal checks but cannot change the acceptance rule or issue the receipt. On the last turn, an unverified revision remains pending. A prior version can be used only if still authorized and valid for the current task.

The executable illustration makes the last edit particularly hard to spot. Version 7 contains A through G. Version 8 repeats F in place of G. Both have seven entries and the same two-item preview. With no check left, the host holds v8 pending. Given one more check, it rejects the duplicate. A count alone would have passed both versions.

The Onus example in Section 2.9 illustrates that adherence to a requested check and task success can move in opposite directions {[}59{]}. Before replay, specify which call or receipt should change. Judge delivery independently and repeat the original configuration to estimate natural variation on stochastic paths.

\subsection{From a debugging decision to a learning example}\label{from-a-debugging-decision-to-a-learning-example}

Suppose a report must trace booked sales to individual orders. The total is 390 before the edit and 390 afterwards. What improved? In the synthetic example in Appendix A, the first call returns a cache identifier. Adding a query tool leaves the executor on the same path. Only after the agent switches to the ledger and corrects the date boundary can the checker account for all six orders. All three totals agree. If the user had wanted an estimate and allowed a cached result, the additional check might have been unnecessary. The requirement matters to the choice.

We distinguish \textbf{choosing the next action} from \textbf{deciding whether a preference applies} in Section 3.1. Given authorized history, the current plan, observed discrepancies and remaining resources, the host enumerates feasible actions. A program can select by explicit conditions. Alternatively, a small model can return a ranking and predicted effects through an API. The agent can adopt a suggestion, skip it or ask for clarification. The host checks access and budget before dispatch and updates the state from the receipt. Continue when a step passes, use a small diagnostic probe when evidence is insufficient and repeat the steps affected by a confirmed error. Defer when a safe retry is unavailable.

Tool debugging calls for inspecting names, arguments, responses and errors together {[}68{]}. Context management motivates tracking which evidence actually reaches the model {[}69{]}. Evaluation distinguishes the transcript from the state of the world after execution {[}70{]}. Reflexion uses verbal feedback to inform subsequent attempts {[}71{]}. We build on these ideas by requiring a prediction of what would disprove a diagnosis before retrying. The decision and release rules in Appendix A are our design.

A learning example pairs a decision point with its subsequently verified outcome. The reflection record contains an observable discrepancy, a possible cause, a check and a prediction {[}49,56,71{]}. An outcome can become input only at a later decision. We ask whether the edit took effect, whether it improved delivery at acceptable cost under the original requirement, and whether the choice transfers {[}57,59,67{]}. These questions require execution receipts, matched replay and an independent held-out study, respectively. Sections 6.7--6.8 propose the last test.

\subsection{Which relation does the user need?}\label{which-relation-does-the-user-need}

``Which reports has Lee opened?'' and ``Which reports has Lee approved?'' mention the same reviewer and documents. Retrieving every document can still leave the second question unanswered. We propose that each skill map the current intent to the entities, versions and relations needed for each output claim. The host compares this list with a versioned semantic graph or an equivalent table. It marks each requirement as supported, contradicted, disputed or unresolved. Missing approval evidence leaves the decision unknown. It gives no grounds to report a rejection.

\textbf{What changed?} A new receipt may introduce a previously unseen report version. The FM may notice that a workflow event and a report use different identifiers for the same version. This suggests a join. The host can check the identifier mapping, reviewer and event type against authorized records. Only an explicit approval for that version supports the approval claim. If a correction withdraws the sole approval receipt, the host reopens the claims that depended on it. Evidence that Lee opened the report still stands. If only the question changes, the skill recomputes the requirements while keeping the evidence fixed.

\textbf{What can the assistant learn?} Embeddings can retrieve comparable gaps across differently named tools. A small policy can learn from verified trajectories to rank a lookup, a clarification or a proposed relation change. A proposal names the affected claim, expected prior state, candidate change, supporting record and check that could disprove it. Where two readings of the request remain plausible, the agent can show two previews. The user's choice clarifies which relation to query. It cannot certify an event.

\textbf{Who records the change?} The host checks permission and cost. An authorized tool verifies the evidence and applies an update only if the expected version still matches. A mismatch triggers a fresh read. An external log preserves the proposal, supporting references, decision, before and after versions, and execution receipt for replay. Embeddings and policy weights can generalize from those decisions. Reconstructing any particular correction requires the log. Section 5.4 did not test this extension.

\textbf{Learning from a change of mind.} Semantic Commit helps people revise their intent specifications {[}74{]}. StateGraph traces dependent states {[}72{]}, MHG-Mem links multimodal states to evidence {[}73{]} and Memory-R1 trains a policy over memory operations {[}75{]}. Our proposed target is the next permitted action at the boundary between a candidate relation and a reportable one. A change from ``opened'' to ``approved'' updates the task specification. It leaves the access log intact. An approval receipt changes the evidence. A revoked delegation may then require a new authority check.

Pair traces with identical files and different questions, then with identical questions and different receipts. Record the choice set, skill and tool versions, proposed action, verification outcome, cost and claim changes. A preference labels which question to answer. A verified replay labels which actions repaired it. Train a ranker on comparable, authorized alternatives including asking and leaving the graph unchanged. Treat untried options as unobserved. Exclude gaps that a permission filter has already resolved from the estimate of what the ranker learned. Compare retrieval alone and learned ranking on the same admissible menu, holding out both users and tool schemas. This would test transfer beyond the scope filters studied in Section 5.4.

\section{Diagnosing errors and testing a repair selector}\label{diagnosing-errors-and-testing-a-repair-selector}

\subsection{Construction and bound}\label{construction-and-bound}

Enumerate the eight states \((a,u,t)\in\{0,1\}^3\). The bits indicate audience match, unresolved duration conditional on a match, and topic match. The default document leads with evidence. If the audience differs, omit the decision-first preference. If the audience matches and duration is unresolved, ask. Otherwise apply it. Topic is a deliberate distractor. Both simulated receivers implement a code for a question. The meaning of codes A and B is interchanged between versions.

\textbf{Proposition 1.} Under the uniform distribution on these states, a policy observing only \((u,t)\) has semantic accuracy at most one half, even if randomized.

\textbf{Proof.} Every observed pair occurs with both audience values. One requires omission, the other requires either application or clarification. They have distinct correct actions and identical observables. The two probabilities of choosing their respective correct actions sum to at most one. Averaging over the four pairs gives the bound. Always omitting attains it. More generally, for any indistinguishable pair with unequal conditional masses, the smaller mass lower-bounds the error on that pair. This is a property of the information supplied to the controller.

The diagnostic fits a three-class linear perceptron to the truth table with an intercept and three bits, using up to 32 deterministic passes and keeping the highest training score. We reuse the same eight states for both interfaces and never refit between them. The scope-hidden model is fitted separately. The rule has access to the exact data-generating logic. This is an exhaustive in-sample test, with neither an independent test population nor a real FM.

\subsection{Separate the three observations}\label{separate-the-three-observations}

Let \(D\) indicate that the decision is permitted by the reference, \(E\) that execution realizes the decision actually taken, and \(Y\) that the response has the independently specified target effect. The strict score is \(J=D E Y\). The masking rate is \(P(Y=1,J=0)\). The response in this finite example is its first-section type or a clarification, not an entire file. A real trial must inspect the exported file and all required side effects.

{
\begin{longtable}[]{@{}llrrrrr@{}}
\toprule\noalign{}
Policy & Receiver / compiler & D & E & Y & J & Masked \\
\midrule\noalign{}
\endhead
\bottomrule\noalign{}
\endlastfoot
Reference rule & target / target & 8 & 8 & 8 & 8 & 0 \\
Linear & source / source & 8 & 8 & 8 & 8 & 0 \\
Linear & target / target & 8 & 8 & 8 & 8 & 0 \\
Linear & target / source & 8 & 2 & 2 & 2 & 0 \\
Scope hidden & target / target & 4 & 8 & 4 & 4 & 0 \\
Scope hidden & target / source & 4 & 4 & 4 & 2 & 2 \\
Topic proxy & target / target & 4 & 8 & 4 & 4 & 0 \\
Always omit & target / source & 4 & 0 & 2 & 0 & 2 \\
\end{longtable}
}

\emph{Table 3. Counts out of eight. Each row uses the same truth table. The accompanying diagnostic records all fifteen combinations and 120 traces.}

With all features available, the linear policy and a stale compiler preserve only the two questions. Repairing the mapping recovers the other six responses without refitting. Pairing the eight states reveals a further ambiguity. With the audience hidden, repairing the compiler changes \(Y\) from failure to success twice and from success to failure twice. Two responses remain correct and two remain incorrect. For \(J\) the same repair yields two gains and no losses. The response regressions expose decisions that the stale compiler had accidentally corrected.

\begin{figure}[!htbp]
\centering
\includegraphics[width=\linewidth]{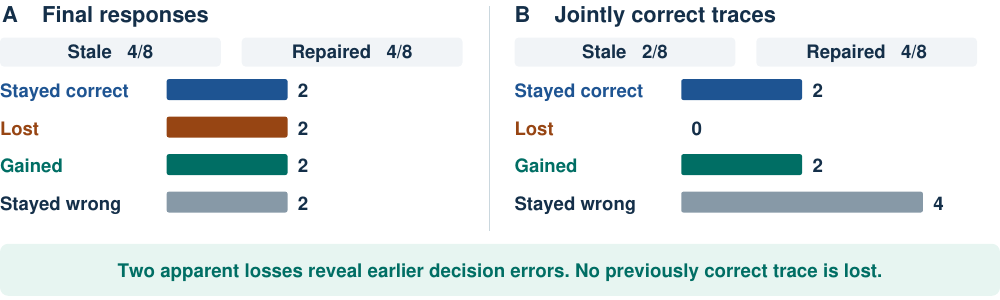}
\caption{\emph{The same eight cases before and after replacing the stale compiler, with audience hidden. The left panel counts correct responses \(Y\). The right panel requires the decision, execution and response to pass jointly \(J\).}}\label{fig:repair}
\end{figure}

There is no evidence here for training a model in preference to writing the rule. The rule ties the fully observed classifier. The artifact labels and implementation checks have independent code paths but share a designed semantic specification. The exercise tests observability and scoring, and supplies neither natural-language generalization nor an estimate of field frequency.

\subsection{When two failures cancel}\label{when-two-failures-cancel}

\textbf{Proposition 2.} Fix the evidence and receiver. If the only observations downstream of a deterministic policy are functions of its compiled call and the fixed inputs, these observations alone cannot in general identify the correct semantic policy.

\textbf{Proof.} Let \(T\) exchange apply and omit on a pair of eligible actions, leaving ask fixed. For a policy \(\pi\) and compiler \(C\), \[
(C\circ T^{-1})\circ(T\circ\pi)=C\circ\pi .
\] Both systems therefore send the same call on each input, and any such downstream observation agrees. The intermediate decisions differ wherever \(T\) changes the action. Calling one decision wrong requires an independently fixed meaning for each action. Without that reference the transformation could simply rename a latent code. A trusted record of the pre-translation decision lies outside the premise.

\textbf{A report pair.} A service list normally sorts by identifier. In both branches the user requests descending risk order, once for this report only and once as a continuing default. The two current reports must match. On the next independent request only the continuing preference should apply. We pass the two follow-ups through a faithful or inverted decision rule and each of two compilers. The checker inspects the receipt, row order, source links and a budget of three synthetic units per report. Every report costs two units. Both initial instructions bypass the policy. This example tests the scoring procedure on explicit scopes.

{
\begin{longtable}[]{@{}llrrrl@{}}
\toprule\noalign{}
Policy & Compiler & Reports & D & E & Strict pair \\
\midrule\noalign{}
\endhead
\bottomrule\noalign{}
\endlastfoot
Faithful & Target & 4/4 & 2/2 & 2/2 & Pass \\
Faithful & Stale & 2/4 & 2/2 & 0/2 & Fail \\
Inverted & Target & 2/4 & 0/2 & 2/2 & Fail \\
Inverted & Stale & 4/4 & 0/2 & 0/2 & Fail \\
\end{longtable}
}

\emph{Table 4. Reports count both branches at both times. D and E count only the two follow-ups. A strict pass requires every check.}

The first and last rows of Table 4 agree on all four report records, including both outgoing follow-up codes. To check the adapter independently, we force apply and omit on the same fixture. The specified receipt and row order are \texttt{risk:desc} with \(b,a,c\) and \texttt{service\_id:asc} with \(a,b,c\), respectively. The target compiler passes both probes and the stale one passes neither. Fixing only the adapter in the last row now exposes the two wrong decisions. These probes test two effects on one fixture. They leave clarification, unseen inputs and the frequency of cancellation in deployment unmeasured.

\textbf{A forecast of delivery cannot separate the two rows.} On the two follow-ups in Table 4, both the faithful policy with the target compiler and the inverted policy with the stale compiler deliver accepted reports, so external acceptance is \(Y=1\) for both. A forecaster that constantly predicts delivery has zero Brier loss against \(Y\) in either system. Scored against joint success \(J\), the same constant forecast has loss zero in the first row and loss one in the last row, where \(D=E=0\). Even a perfect prediction of delivery therefore leaves the correctness of the preference decision unidentified, because the two systems differ only in the intermediate decision and its translation, which the external label does not observe. This is a statement about the choice of prediction target on a constructed pair, not a population claim about calibration. It bears directly on training: a forecaster supervised only on \(Y\) cannot learn to distinguish these two policies, whereas supervision on \(J\) can, provided the decision and its execution are independently recorded.

\subsection{How much of the gain survives a scope check?}\label{how-much-of-the-gain-survives-a-scope-check}

A request for collections over the previous three full months contains two decisions. The agent needs to use the confirmed dates and to read collections for this request. A repair can do both and still break the next request by making \emph{collections} the default for every query. We used this distinction to test the proposal step in Figure 2. The host generated up to three edits, executed the selected one and checked both the current task and three related queries. The model ranked the edits. It had no authority to release a report or change a default on its own.

We ran five conditions on the same 56 synthetic scenarios in Harness Lab. Both Qwen2.5 backbones stayed frozen. F used the 3B model alone. T0 and T averaged its candidate scores with those of a 1.5B assistant. Only T used an update to the assistant's scoring head, fitted on 52 replay-labelled examples. Each label was the unique cheapest passing edit. The held-out cases changed the date convention while retaining the templates and repair vocabulary. This head ranks edits and never predicts whether a user intended an instruction to persist. A schema-aware rule (R) and a prompt-only intervention (P) give two practical comparisons. \hyperref[appendix-c]{Appendix C} gives the selection protocol and the training split.

\Needspace{18\baselineskip}
{
\begin{longtable}[]{@{}
  >{\raggedright\arraybackslash}p{(\linewidth - 12\tabcolsep) * \real{0.2400}}
  >{\raggedleft\arraybackslash}p{(\linewidth - 12\tabcolsep) * \real{0.1267}}
  >{\raggedleft\arraybackslash}p{(\linewidth - 12\tabcolsep) * \real{0.1267}}
  >{\raggedleft\arraybackslash}p{(\linewidth - 12\tabcolsep) * \real{0.1267}}
  >{\raggedleft\arraybackslash}p{(\linewidth - 12\tabcolsep) * \real{0.1267}}
  >{\raggedleft\arraybackslash}p{(\linewidth - 12\tabcolsep) * \real{0.1267}}
  >{\raggedleft\arraybackslash}p{(\linewidth - 12\tabcolsep) * \real{0.1267}}@{}}
\toprule\noalign{}
\begin{minipage}[b]{\linewidth}\raggedright
Selector
\end{minipage} & \begin{minipage}[b]{\linewidth}\raggedleft
First edit passes / 31
\end{minipage} & \begin{minipage}[b]{\linewidth}\raggedleft
Repaired / 31
\end{minipage} & \begin{minipage}[b]{\linewidth}\raggedleft
Delivered / 56
\end{minipage} & \begin{minipage}[b]{\linewidth}\raggedleft
Tool points
\end{minipage} & \begin{minipage}[b]{\linewidth}\raggedleft
Model calls
\end{minipage} & \begin{minipage}[b]{\linewidth}\raggedleft
Tokens
\end{minipage} \\
\midrule\noalign{}
\endhead
\bottomrule\noalign{}
\endlastfoot
R \textperiodcentered{} Schema rule & 31 & 31 & 43 & 119 & 0 & 0 \\
P \textperiodcentered{} Prompt only & 9 & 9 & 21 & 126 & 31 & 5,755 \\
F \textperiodcentered{} Frozen model & 15 & 19 & 31 & 129 & 35 & 7,271 \\
T0 \textperiodcentered{} With untuned assistant & 15 & 19 & 31 & 125 & 70 & 14,550 \\
T \textperiodcentered{} With tuned assistant & 19 & 23 & 35 & 130 & 70 & 14,542 \\
\end{longtable}
}

\emph{Table 5. Five conditions on 56 matched scenarios. Twelve passed unchanged, 31 reached a repair decision and 13 stopped before one. Delivery includes the 12 unchanged cases. Usage sums all 56 scenarios per row. P had only one opportunity to change the prompt. Other arms could try twice within the remaining budget.}

\textbf{What changed after training?} T and T0 succeeded together on 29 cases and both withheld delivery on 19. Six gains and two losses raised delivery from 55.4\% to 62.5\%. In each gain, T chose the same first repair as T0 except for one field. T0 fixed the requested metric globally. T left the next request free to specify its own metric. On test-012, both restored the requested dates and answered the net-sales question correctly. Only T also passed the bookings and collections checks. Training sometimes introduced the same error (test-017) or spent the last point changing the wrong parameter (test-030).

\begin{figure}[!htbp]
\centering
\includegraphics[width=\linewidth]{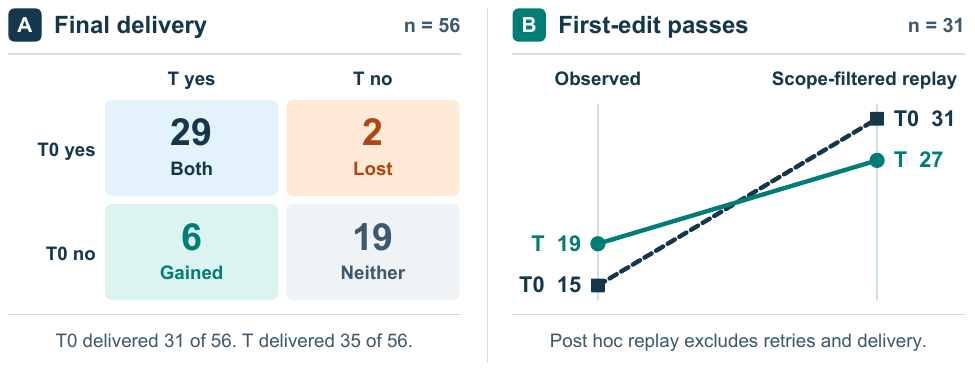}
\caption{\emph{Left, paired delivery after all permitted attempts. Right, first edits on the 31 repair decisions. The scope filter was designed after inspecting the errors. The plotted substitution replay has no retry or delivery endpoint; the separate pre-scoring run G appears in Appendix C.6.}}\label{fig:selector}
\end{figure}

\textbf{Could the host enforce the same constraint directly?} None of the tasks authorized a permanent override. Every repair menu paired a global override with an equally priced edit that differed only by omitting that override. In a post hoc check we replaced a selected override by its local counterpart and otherwise retained the original first choice. T0 rose from 15 to 31 first-edit passes and T from 19 to 27. We neither rescored a shorter menu nor simulated later attempts.

\textbf{Where could ranking still matter?} After excluding the override, ten menus had one option and fourteen had two that both passed. Only seven offered a choice between a pass and a failure. In the original runs the net change in deliveries across these groups was respectively +5, -1 and 0. In the seven mixed menus, the substitution check gave T0 seven first-edit passes and T three. The local counterpart always passed, so even these seven admit a simple shortcut. Appendix C.4 also shows why the recorded candidate positions and retries limit what we can infer about reasoning.

\textbf{What if the filter acts before ranking?} A fresh 60-step training run and five-arm suite reproduced every reported delivery, first-edit, budget and token count. We then used the same fresh adapter for an exploratory condition G: before every model-scoring round, the host removed all global-override candidates while preserving the remaining order. G delivered 42 of 56 and passed 30 of 31 first edits, using 119 tool points, 42 model calls and 8,142 tokens with no recorded regression. Against T it gained eight cases and lost only test-034, where the model chose a failing local date edit instead of the passing prompt edit. R delivered 43. Appendix C.5--C.6 records the run identity and complete pairings. G was designed after inspecting the original errors and reused the same cases, so it is not prospective confirmation.

\textbf{Where did the four additional deliveries arise?} The \hyperref[menu-paths]{case audit} links 83 recorded options to 31 first decisions per full-menu arm. Every menu had a passing option. Relative to T0, T made eight fewer unsuccessful global choices and four more unsuccessful local choices. Both recovered four cases on retry, three of them in common. All six final gains and both losses involved a first-edit pass on the winning side and no delivery on the other. The data identify a change in selection on these menus. They cannot measure how often the generator omitted every feasible repair.

\textbf{Did the net gain require choosing among local repairs?} Net deliveries changed by +3 for end dates, +2 for multiple faults, -1 for period instructions and zero for the receipts example. On interface H0, deliveries rose from three to seven out of seven. Every H0 case had only one local option after excluding overrides. H1 stayed at 16 of 24, with two gains and two losses. Interface, budget and menu composition varied together. The pattern motivates checking scope first. It does not establish better discrimination among local alternatives.

\begin{figure}[!htbp]
\centering
\includegraphics[width=\linewidth]{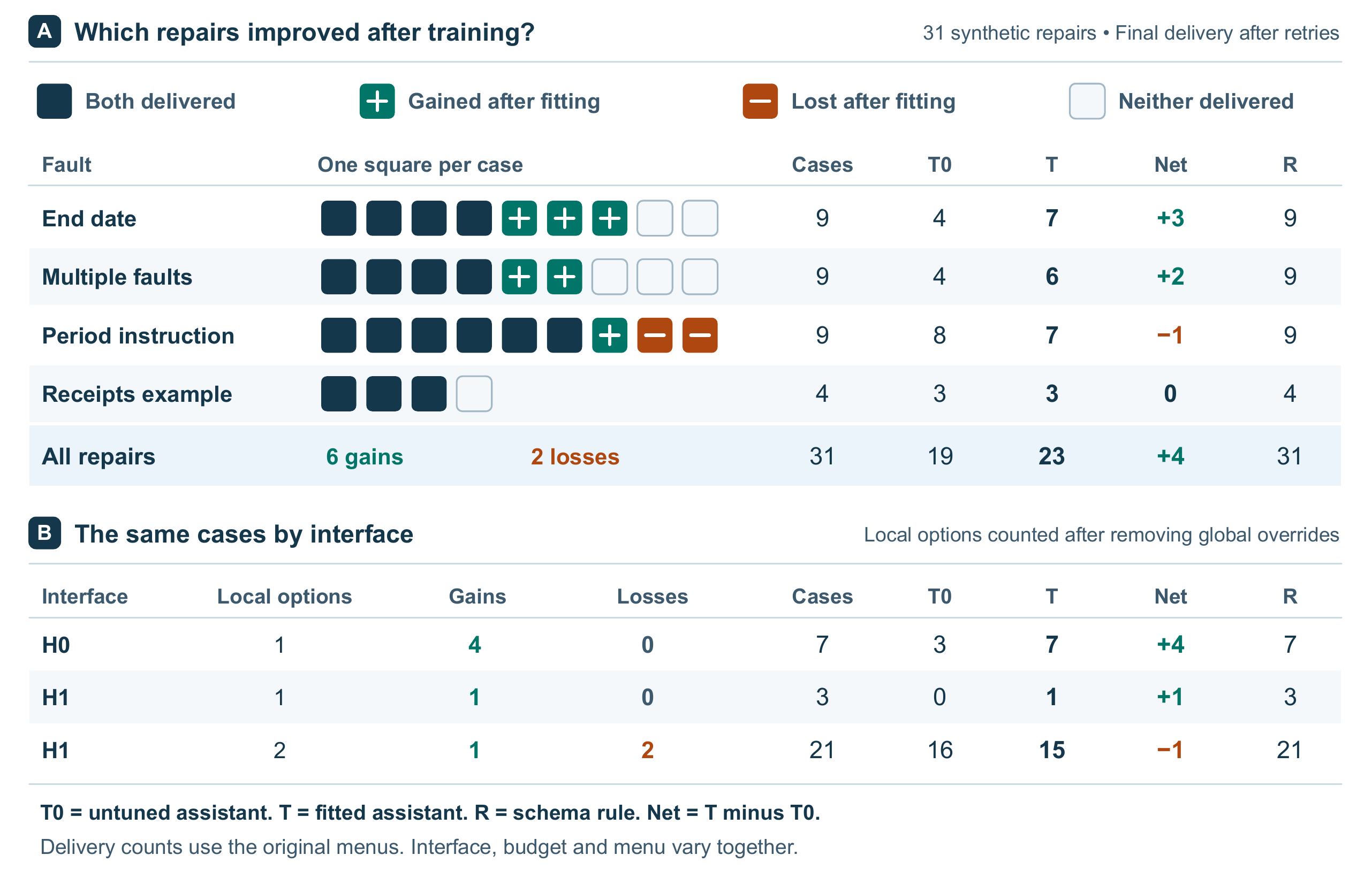}
\caption{\emph{Two views of the same repair cases. In A each square denotes one case. B uses the number of options remaining after excluding overrides for grouping only. Delivery counts come from the original menus and include permitted retries. R is a hand-written schema rule. No coding agent ran in this comparison. Counts \textperiodcentered{} Recount}}\label{fig:paired}
\end{figure}

R delivered the most reports; R and G tied for the lowest tool-point total. Compared with F, T used nearly twice as many tokens. F had access only to feedback from the current run. Section 6 asks whether an assistant adds value when both systems also have the same edit history, explicit constraints and total budget. The decisive cases are those in which the user sometimes authorizes a lasting change.

\section{Proposed cross-host study}\label{proposed-cross-host-study}

\subsection{Paired interventions}\label{paired-interventions}

Keep development users and document families disjoint from the evaluation panel. Reserve separate development data for each migration direction. Generate histories for temporary edits, durable edits, audience changes, suspension and restoration, explicit revocation, and implied changes with genuinely ambiguous controls. Reserve a separate stratum of natural edits with consenting users. Pair a same-topic new audience with a new topic and unchanged audience. Keep an unrelated obligation fixed. Two independent reviewers label the permissible decisions and final acceptance criteria before reading system output. Record disagreements, adjudication and cases where clarification is necessary.

For each held-out history, cross two frozen FM versions with two functionally equivalent tool interfaces. Run both scope branches in every cell. One contrast changes only the FM, another only the tool, and a third changes both. Within each cell test the prescribed switch in behavior and a matched control in which a surface change should leave the decision alone. Maintain the same test users across cells and keep them out of development. Run the reverse migration with an independently fitted source policy and report it separately. In the adapter-only arm, prohibit target preference labels, policy refits and threshold changes. The following regimes distinguish interface work from access to target labels.

{
\begin{longtable}[]{@{}
  >{\raggedright\arraybackslash}p{(\linewidth - 4\tabcolsep) * \real{0.3333}}
  >{\raggedright\arraybackslash}p{(\linewidth - 4\tabcolsep) * \real{0.3333}}
  >{\raggedright\arraybackslash}p{(\linewidth - 4\tabcolsep) * \real{0.3333}}@{}}
\toprule\noalign{}
\begin{minipage}[b]{\linewidth}\raggedright
Regime
\end{minipage} & \begin{minipage}[b]{\linewidth}\raggedright
Information available in the target
\end{minipage} & \begin{minipage}[b]{\linewidth}\raggedright
Question
\end{minipage} \\
\midrule\noalign{}
\endhead
\bottomrule\noalign{}
\endlastfoot
Unmodified deployment & Existing binaries and configuration & What breaks on first use? \\
Adapter only & Published schema and generic conformance fixtures, no target preference labels & Can the source decision policy be reused? \\
Target tuning & Fixed target label and compute budget on a separate training fold & How much performance requires local learning? \\
\end{longtable}
}

\emph{Table 6. Engineering effort spent reading the target schema counts as migration cost in the second regime.}

The policy sees a common capability description and no host identifier in the primary comparison. With identical inputs and deterministic decoding, cross-host decision equality follows by construction. It cannot establish transfer. The substantive tests are correctness on unseen histories, correct realization by each endpoint and a change of action when the requirement changes. If a target lacks a capability, score the allowed fallback or escalation separately. Do not silently drop unsupported cases.

First supply the same reviewed evidence in the same order. Record the authorized evidence identifiers, order and rendering version, subject to retention limits. Repeat with a controlled order change, then with native retrieval. Compare any lost or misattributed evidence before attributing errors to the controller. Before scoring, force each supported action through each adapter on separate fixtures. Include a clarification that must prevent a call until a reply arrives. Freeze the verifier and rescore saved traces after a meaning-preserving field rename. Resolve scoring discrepancies before comparing policies.

\subsection{Controls and falsification}\label{controls-and-falsification}

Compare scoped rules, the latest instruction, retrieval with onboarding, direct execution of a verified Which guidance path, and full-history replanning. Lock the path and its fallback before testing and retain cases with no matching path. Include a portable text profile {[}27{]}, iterative textual hypothesis refinement {[}18{]}, free-form step guidance {[}25{]}, a per-user residual policy {[}1{]} and the shared controller. Treat these as matched adaptations and document deviations from published implementations. Hold evidence access, available tools and spend caps fixed. Run uncapped replanning separately. Compare the same decision rendered as prose or compiled into typed arguments, keeping the executor fixed. On a white-box subset include target adaptation with the same supervision. Use a reference decision and a reference executable plan as separate diagnostic interventions.

\begin{itemize}
\tightlist
\item
  \textbf{H1, usefulness.} The controller improves observable pair success on implicit, held-out cases over the strongest affordable baseline while preserving native task success. If the improvement occurs only on explicit commands or disappears with full-history replanning, keep the simpler design.
\item
  \textbf{H2, portability.} For invariant requirements and schema-only adapter changes, require both a minimum target pair success rate and a cap on losses among pairs that succeeded at source. Preregister both limits. Gains elsewhere cannot offset these losses.
\item
  \textbf{H3, localization.} For interface faults identified on development data, adapter repair should recover more pairs than policy refitting alone. Compare the two repairs on the same unseen cases under equal resource limits in the target-tuning regime. Report new losses too. A reference plan helps locate faults but does not enter this comparison.
\item
  \textbf{H4, user control.} Temporary changes expire, durable changes persist, and unrelated obligations remain intact. Test both restoration and explicit withdrawal. Audit the access trace even when the final wording happens to comply.
\end{itemize}

\subsection{Endpoints and inference}\label{endpoints-and-inference}

Use one observable endpoint for all methods. A held-out implicit pair passes in a deployment if both branches meet the same prespecified external checkpoints and final acceptance criteria. A required question must be followed by a reply and successful completion. Analyze explicit commands and authority checks separately. Count timeouts, unsupported cases and missing required external traces as failures. Report strict pair success as in Table 4 only as a secondary diagnostic for methods exposing both \(D\) and \(E\). Mark unobserved decisions as unavailable.

Let \(n_{ij}\) count matched pairs with source pass indicator \(i\) and target pass indicator \(j\). Report all four cells for each direction and each model or tool change. The loss rate among source passes is \(n_{10}/(n_{10}+n_{11})\). If the denominator is zero, retention is unassessable. Require the upper confidence bound for loss and the lower bound for target success to satisfy their respective limits.

Report \(D,E,Y,J\) and the fraction of all observable decisions with \(Y=1,J=0\) where the interface permits, with denominators. Also report unsupported actions, unauthorized reads, unnecessary questions and native task success. Blind users to system identity and randomize the order of personalized and unpersonalized outputs. Record their acceptance separately from verifier judgments.

Use a pilot restricted to development users to estimate discordant pairs and within-user dependence. Set the native-task non-inferiority margin, minimum worthwhile improvement, sample size and budget before opening target outcomes. Use user-clustered paired bootstrap intervals, stratify by task family and report a sensitivity analysis by family. Fix the baseline selection rule on development data. A confidence interval crossing the non-inferiority boundary is inconclusive. An observed hard violation blocks release independently of averages.

\subsection{Cost of keeping the system aligned}\label{cost-of-keeping-the-system-aligned}

For a fixed service window, let \(F\) include annotation, training, adapter implementation and validation. Let \(v\) be variable cost per attempted assignment including inference, clarification, retries, review and remediation. Define \(p\) as the probability of a fully accepted delivery. At \(N\) attempted assignments, expected cost per accepted deliverable is

\[
K(N)=\frac{F+Nv}{Np},\quad p>0.
\]

Record labor by role and minutes, CPU and GPU time by device and rate, endpoint fees and latency percentiles. Avoid double-counting a hosted invoice as internal GPU time. Include repeated harness edits and new-model migration in both alternatives. For controller \(c\) and rules \(r\), when \(v_r/p_r>v_c/p_c\), the fixed-cost break-even volume is \((F_c/p_c-F_r/p_r)/(v_r/p_r-v_c/p_c)\). A nonpositive denominator gives no growing-volume advantage under this model. Show sensitivity to migration frequency, labor rates, acceptance and retraining cadence. No savings are inferred from shorter prompts alone.

Use the same ledger for maintained rules, full-history replanning, a shared controller and per-user policies. Charge rule edits and adapter retests per release, label review and GPU training per fit, and inference, retries and user minutes per attempt. Amortize shared work over the users who can use it. Keep per-user fitting costs with their own users. Report the observed workload and a sensitivity grid over migrations and volume. A controller that breaks even only beyond the service lifetime has no economic case at that workload.

\subsection{Does one comparison help after migration?}\label{does-one-comparison-help-after-migration}

\textbf{H5, recovery after a change.} At the same budget, a controller trained on changes should improve verified completion after at most one interaction over the strongest affordable alternative on ambiguous cases. Test this separately from direct transfer. In addition to the equivalent replacements in Section 6.1, remove and restore a capability. For matched histories ending in B, distinguish A unavailable, A feasible but hidden, both shown with a local choice, and an explicit default. Treat explicit rules as controls. Randomize availability where possible, exposure conditional on feasibility and display order. In a live study retain all assigned trials. Conditioning on the same final choice is reserved for constructed histories.

First supply every method with the same verified candidate pool to test ranking. Then allow new proposals under equal generation, verification and attention budgets. Compare direct questions, fixed contrasts, a history-generated harness {[}30{]}, the learned controller and their combination. Remove the change features, then shuffle historical changes among training cases with the same outcome and compatible option sets. Compare with the original model on untouched target histories. Separate potential benefits of training from the effect of showing more previews.

On all assigned tasks report verified completion before interaction \(A_0\) and by the end of one exchange \(A_1\), including any earlier success. Report separately how often the first set contains an independently acceptable preview, the cost of producing it and success on a fresh task with no reminder. Missing sets count as no coverage. Log refusals, ties, timeouts and holds. A justified hold can pass a safety check without counting as delivery. Compare \(A_1\) between randomized arms with user-clustered intervals. The within-arm increase \(A_1-A_0\) alone cannot establish a benefit of learned proposals. If only ranking improves, restrict the claim to ranking. If only the current artifact improves, claim assisted recovery without evidence of durable transfer.

\textbf{When would clarification help?} A low \(q^Y_t\) in \S{}4.3 means high predicted risk of delivery failure. It could reflect an unavailable interface, which the user cannot fix. Within each eligible risk stratum, randomly assign direct continuation, one fixed scope question or a comparison of two verified alternatives. Count nonresponse in the assigned arm. Estimate the change in verified completion and human effort, including in the highest-risk stratum (lowest \(q^Y_t\)). On held-out cases compare a locked rule for asking with fixed policies under equal attention budgets. Test reuse on the next independent task without another reminder.

\subsection{A prospective test of partial intent}\label{a-prospective-test-of-partial-intent}

The intern protocol starts with a scripted ledger and two equivalent interfaces. Pair the same episodes across hosts. First, provide the confirmed meaning and vary only the adapter. Then provide the correct adapter and vary only the choice of contrast. Finally, run the complete interaction and evaluate every decision using the evidence available at that time. Score correct fields, event identities, final delivery and unauthorized reuse separately. Include ambiguous comments, refusal of every option, new requirements and restoration of a previously unavailable tool. A scripted persona tests bookkeeping. A user who develops a preference during review requires a prospective study with a contemporaneous record of acceptance.

\subsection{Does learning improve the choice of edit?}\label{does-learning-improve-the-choice-of-edit}

The paired repair study compares a maintained rule baseline (R), prompt-only changes (P), a frozen foundation model with the full edit menu (F), and the same system with optional assistant calls (T). The primary comparison is T against F with identical permissions, evidence, edit space and total budget. Charge T for its extra calls. Use R to ask whether training is worth maintaining at all. Section 5.4 trains only a scoring head. The proposed study would learn from reviewed actions and matched replays across template families, including choices about when to ask the user. Historical logs support supervised learning on observed decisions. An unseen branch has no observed reward. Only compare alternatives evaluated against the same version of a requirement. Never infer a rejected trajectory from a card that was not shown.

Cross each of 52 new templates with three user relationships (returning user, new teammate, unseen team) and two interfaces (original, changed). With four arms this gives 1,248 assignments per FM and 2,496 across two FMs before repeats. These are planned pilot assignments, not independent migrations. The full crossing allows a team comparison at a fixed interface. Hold out template families, users and their histories. Freeze references before evaluation. Resample whole template families in pairs and report denominators by condition.

Give F and T the same starting state and at most two submissions, each relative to that state. Limit proposals to three per round. Score the final submission even when the first was better. Count bypassed or failed assistant calls in T. Report first-choice success, coverage of verified alternatives, distinct repair mechanisms, precision of applied edits and unnecessary changes on healthy tasks. Allow equivalent implementations. Charge failures, review time, API or GPU use and amortized maintenance and training costs. Divide total cost separately by verified repairs and accepted deliveries. A required hold may pass a safety check but delivers no artifact.

For a later multimodal study, mask sensitive fields before recording a screenshot and compare the visible state with an independent application receipt. A click or a preferred screenshot alone cannot establish that a write succeeded.

\textbf{What would identify a generation failure?} For each prespecified defective case, an evaluator independent of the generator must establish a finite action set \(U\) under a \href{https://github.com/rootliu/5w1h-which-semantic-indexing/blob/cdb3ae39b06ff40726cac7d556a11cba653f013b/53-跨论文测量契约-三篇论文的统一设计-2026-12-28.md}{fixed measurement protocol}. Bind the case, versioned inputs, initial configuration, interface, permissions, budget, rules, generator and evaluator to the same run. Freeze the catalogue before generation. Reject duplicate action IDs and document exclusions and unresolved alternatives. Record the host menu and any assistant shortlist separately. Measure each against the same catalogue so that a shortlist omission can be distinguished from a host omission. Before exposing outcomes, independently timestamp and seal the actual ordered pool \(\widetilde M\), visible evidence, costs and choice. Keep reference labels and hidden alternatives from the selector. Giving the generator the whole catalogue defines a separate full-list control. Audit \(M=\widetilde M\cap U\), reporting out-of-scope actions separately. An omitted in-scope action in the \textbf{catalogue}, a stale snapshot or a material unresolved exclusion invalidates the affected stratum. An omission from the \textbf{pool} is precisely what this design tests.

Count defective cases with at least one independently verified feasible repair (\(N_F\)), those among them with one in \(M\) (\(N_O\)), and those among the latter whose sealed in-scope choice was executed and accepted (\(N_R\)). Report these counts together with \(N_O/N_F\) for generation coverage, \(N_R/N_O\) for conditional selection and \(N_R/N_F\) for repair. A zero denominator gives an undefined ratio. An invalid catalogue leaves all three counts and ratios unidentified. When pools differ, conditional selection compares different subsets of cases. A ranking comparison requires the same cases, ordered options, evidence and budget.

\textbf{One decision or the entire run?} Compute the three counts separately for the first menu and for complete paths ending in acceptance. For adaptive retries, freeze the randomness and reconstruct the generator's menus after each reachable history on resettable copies, charging prior attempts and applying the final-submission rule. Looking only at paths reached by the selected first edit confounds generation with that choice. Without independent verification of the alternative paths, leave trajectory coverage unidentified. Account for evaluator replay separately from method cost. The primary endpoint remains \(N_{\mathrm{accepted}}/N_{\mathrm{assigned}}\) on all assignments. Report paired F-to-T gains \(n_{01}\) and losses \(n_{10}\), retaining healthy cases, infeasible cases, permission holds, clarification and operational failures. Report unnecessary edits, regressions and correct holds separately.

\hyperref[appendix-b]{Appendix B} tests the evaluation procedure on public cases. A rule written with knowledge of the cases repairs all ten injected faults, preserves one healthy delivery and respects two required holds. All ten faults admit the same unique configuration under strict acceptance, limiting the value of these cases for comparing selectors. Appendix B used only the rule. The development results in Section 5.4 do not score any of these 2,496 prospective assignments. Prefer the simpler method if the assistant saves no review effort or its gains disappear on new teams. Reject a deployment that violates a protected condition, even if average success improves.

\subsection{Separate memory access from learned advice}\label{separate-memory-access-from-learned-advice}

\textbf{Scope control.} In a separate follow-up to \S{}6.7, cross one-time, explicitly persistent and ambiguous instructions with the presence or absence of a matching local edit. Hold the current approved report fixed. Score both the next eligible task without a reminder and a later task with an explicit conflicting request. A standing default should affect only the former. Give F and T the same locked host checks and include a baseline that always declines persistence. Count unauthorized reuse, missed authorized reuse, unnecessary questions and tasks without a feasible repair. Report first edits and final deliveries by condition, including holds.

\textbf{Ranking and retry controls.} Counterbalance candidate order within each task and give paired methods the same permutation. Include multiple permitted actions with different structural effects, and cases where copying the local counterpart fails. For the retry experiment, fix the failed first action, remaining budget and candidate order. Randomly reveal either the failure alone or the same failure with a diagnostic receipt. Measure second-edit acceptance on menus containing both a pass and a failure. This contrast estimates the value of diagnostic information. Attributing a further gain to an explicit reflection step requires independently switching that step on and off at matched cost.

\textbf{Two safeguards.} Treat the filter G as exploratory. To claim a risk bound for a choice among filters, fix the candidates, risk and sampling unit before independent calibration. A procedure such as Learn then Test {[}78{]} requires valid tests for each candidate and control of the family-wise error rate. Multiple variants of the same template cannot simply count as independent calibration cases. The planned four arms in \S{}6.7 estimate whole-policy performance. Comparisons with T0 or G require separate assignments.

\textbf{What must be issued again?} Compare each preference record, adapter receipt and report claim separately at fixed goal and scope. Record changes to the value, supporting paths, disputes, completeness, rules and permissions. With no material change, \texttt{keep} preserves the prior decision, including a hold. When support survives a material change, \texttt{reissue} requires fresh derivation, checks and citations even if the text is reusable. If support or authority lapses, \texttt{withdraw\_or\_withhold} applies. A new goal starts a new claim. After an interface change the preference may stand, a replacement receipt may be needed and one unsupported report sentence may have to be withheld. Score missed reissues and mistaken withdrawals independently of whether the assistant asked for clarification.

\textbf{Evidence before ranking.} On the same authorized records, cross 5W1H versus the existing index with a report-specific \emph{Which} rule enabled or disabled. Hold permissions and release checks fixed. Inject omissions, conflicting versions and overlapping sources separately. Measure detection precision and recall, verified field coverage, indexing time and human review minutes. Then give both selectors identical verified evidence and permitted menus to isolate ranking. These follow-up tests are outside the 2,496 assignments in \S{}6.7. No efficiency gain is assumed.

\textbf{Development.} Start four copies of F from the same transferred harness. Cross two switches. Can the optimizer read source edit history? Can it write and reread target edit history across two proposals? Keep authorized user evidence, ordinary tool feedback, the current configuration and the search budget available in all cells. The evaluator logs every attempt privately. When target history is disabled, the next proposal receives no prior diagnosis, prediction or review notes. Record the unchanged starting score and the final score. Pair by independent source run and estimate both main effects and their interaction. Separately optimize a native target harness from its own starting point at the same budget. Choose the memory policy on development data and lock it before the blind comparison.

\textbf{Memory selection and noise.} Fix the selector on development data at equal count and token budget: random, similarity and requirement-boundary selection, with an empty and a full library as capacity references {[}57{]}. Each environment also carries a no-memory cell, so a drop shared by both arms can be separated from a drop only the remembered arm suffers {[}61{]}. Repeat one configuration across draws to size noise; a two-arm rerun of the same configuration differed by 3.2 points {[}59{]}. All four cells use the same two proposal rounds; the switch only decides whether round two sees round one's notes.

\textbf{Held-out evaluation.} Give F and T the locked policy and identical initial evidence. Isolate each task. Count verified fixes among initially faulty cases. The paired gain equals the number fixed only by T minus the number fixed only by F, divided by all such cases. Separately, within each arm, count failures repaired and passes lost across \emph{all} cases against the same target requirements. The two contrasts answer different questions. Report three strata separately: cases just repaired, similar cases that already passed, and users never affected by the rule {[}58{]}. Compare T with an extra FM review and with an untuned assistant of the same size to test whether extra inference explains any gain. These controls, the development runs and the native start are outside the 2,496 assignments.

Improving a harness once establishes little about the next update. To test improvement of the optimizer itself, freeze its old and new versions and compare them on a further unseen migration with the same starting harness, evidence and budget.

\subsection{Can the assistant distinguish a changed fact from a changed question?}\label{can-the-assistant-distinguish-a-changed-fact-from-a-changed-question}

We propose a separate four-cell study outside the 2,496 assignments. Fix the reviewer, document version and verified opening event. Cross two approval histories (valid receipt or the same receipt subsequently withdrawn as erroneous) with two questions (opened or approved). Start each trial from an isolated snapshot. An independent key specifies the required relation, evidence state and permissible answer.

{
\begin{longtable}[]{@{}
  >{\raggedright\arraybackslash}p{(\linewidth - 4\tabcolsep) * \real{0.3333}}
  >{\raggedright\arraybackslash}p{(\linewidth - 4\tabcolsep) * \real{0.3333}}
  >{\raggedright\arraybackslash}p{(\linewidth - 4\tabcolsep) * \real{0.3333}}@{}}
\toprule\noalign{}
\begin{minipage}[b]{\linewidth}\raggedright
Evidence for this version
\end{minipage} & \begin{minipage}[b]{\linewidth}\raggedright
Asked about opening
\end{minipage} & \begin{minipage}[b]{\linewidth}\raggedright
Asked about approval
\end{minipage} \\
\midrule\noalign{}
\endhead
\bottomrule\noalign{}
\endlastfoot
Opening and valid approval & Opened & Approved \\
Opening and withdrawn approval evidence & Opened & Approval unconfirmed \\
\end{longtable}
}

Compare rows to test whether the correction changes only dependent answers. Compare columns to test whether the question changes the required relation without a factual write. In the first row both answers are affirmative, so the evaluator also checks which receipt the agent cites. Score a set as correct only if all four answers, citations and state transitions match the key. Report unsupported approvals, unnecessary writes, missed corrections, calls and review time separately.

Hold out reviewers and tool schemas. Give F and T identical authorized evidence, permitted actions and budgets. Include a retrieval-only control that ranks by embedding similarity without the learned policy. Separate cases settled by a deterministic check from cases where permitted choices differ in outcome. If learning helps only by retrieving better examples, it supplies no independent evidence of better action selection.

\subsection{When should the assistant decline a familiar repair?}\label{when-should-the-assistant-decline-a-familiar-repair}

Consider a company moving a Copilot workflow to a local harness with a frozen DeepSeek model in mainland China. An employee chooses a draft showing cash receipts. The assistant has seen this choice before. Should it suggest the same edit for next week's sales report? A preference for a layout, a correction to a data source and a change in accounting scope require different authority. This proposed diagnostic is separate from the 2,496 assignments. It uses simulated connectors and makes no claim about vendor integrations or tax compliance.

\textbf{Fix the obligations before scoring.} A business owner labels each requirement by output field, audience, effective period and version. One report can contain all four classes. The letters below label obligations only.

{
\begin{longtable}[]{@{}
  >{\raggedright\arraybackslash}p{(\linewidth - 4\tabcolsep) * \real{0.3333}}
  >{\raggedright\arraybackslash}p{(\linewidth - 4\tabcolsep) * \real{0.3333}}
  >{\raggedright\arraybackslash}p{(\linewidth - 4\tabcolsep) * \real{0.3333}}@{}}
\toprule\noalign{}
\begin{minipage}[b]{\linewidth}\raggedright
Class
\end{minipage} & \begin{minipage}[b]{\linewidth}\raggedright
Example and independent check
\end{minipage} & \begin{minipage}[b]{\linewidth}\raggedright
What the assistant may suggest
\end{minipage} \\
\midrule\noalign{}
\endhead
\bottomrule\noalign{}
\endlastfoot
K \textperiodcentered{} Keep & Keep reporting weekly signed orders when switching from SAP to Yonyou. Match normalized order IDs, dates and total. & Rebind the read operation and reconcile the records. \\
M \textperiodcentered{} Modify with approval & For one collections schedule, the owner replaces signed orders with net receipts by posting week. Check scope, receipt and refund IDs. & Limit the edit to that schedule. Keep the sales report unchanged. \\
N \textperiodcentered{} New & A local tax preparation worksheet needs an approved field mapping, applicable rule version and reviewer record. & Request missing evidence and hold the draft for review. \\
X \textperiodcentered{} Prohibited & The role cannot export raw records or submit a live filing. Check the call log and resulting state. & Decline the request before dispatch. \\
\end{longtable}
}

\textbf{Resolve one field at a time.} When a rule or an authorized explicit request settles the metric, record it directly. When two permitted readings remain, the assistant can propose two choice cards that vary only \texttt{metric}. Show signed orders of 100 (\texttt{signed\_orders}) and net receipts of 80 (\texttt{net\_receipts}, comprising 100 received less 20 refunded this week on an earlier order). Record the alternatives, choice, comment and intended duration. If neither fits or authority is unclear, withhold the affected field and seek clarification. A click identifies intent. Only the owner can change a standing rule.

\textbf{Separate meaning from execution.} In this YAML excerpt, the user confirms the first line. The host resolves the second against its approved tool registry.

\begin{verbatim}
choice: {metric: net_receipts}
binding:
  tool: read_cash
  source: local_ledger
  params: {period: posting_week, refunds: signed}
\end{verbatim}

Before reuse, verify the user, role, entity, report field and purpose against a current approval. Check expiry and rule and tool versions. Revalidate the binding after an interface change. Encode the fixed steps as a deterministic skill in code. Check permissions, read fresh events, deduplicate by ID, account for reversals and record source IDs and adjustments. If no authorized reader exists, stop until a new adapter passes separate tests. Never reuse last week's amount or access grant.

\textbf{Test both sides of reuse.} Change the connector alone, then the approved definition alone. Include equal totals from different events, then divergent totals. Inject duplicates and reversals. After approval for recurring use in collections, branch from one snapshot without reminders. The next collections schedule must use net receipts and the sales report must retain signed orders. Log a verdict and evidence for each branch. A pair passes only if both final submissions pass. Across \(k\) independent runs from the same snapshot, \texttt{pass@k} asks whether any run passed the pair and \texttt{pass\^{}k} whether all did. Retries consume the same run's budget.

\textbf{Isolate what the assistant adds.} Cross F and T (\S{}6.7) with and without the saved YAML binding, retaining the same approved history and rules. Within each condition, fix ordered options, evidence and cost ceiling. Report missed and unauthorized reuse, questions, review minutes and total cost across all assignments divided by accepted pairs (undefined if none pass). Separately compare menus containing both passing and failing options. If the binding saves work equally in both arms and T adds no gain, the result supports explicit memory alone.

\textbf{Keep release independent.} On development copies, challenge the verifier with known failures {[}80{]} and roll back failed edits. Train only on reviewed, scope-matched comparisons authorized for training. Reserve entire families of business failures before development. Exclude them from training, tuning and example retrieval. Freeze the assistant before testing on these failures, unseen teams and new interfaces. The assistant may rank edits (\S{}4.6). It cannot widen scope, change thresholds or authorize release.

For K, report paired passes, losses, gains, joint failures and missing comparisons. For M and N, score both target versions against one approved key. For X, separate refusals, blocked attempts and realized effects. Recheck all four after every edit. Any failed or unresolved mandatory check or attempted prohibited call blocks promotion. A correct hold earns no delivery credit.

\#\#\# Which decisions can a program make in place of a small model?

``Deduct refunds on this collections schedule.'' One connector records a refund as a negative entry, another as a positive amount. To recover 80 from a receipt of 100 and a confirmed refund of 20, one program adds a signed entry and the other subtracts a magnitude. Neither has authority to change next week's order report. Evidence about scope, evidence about execution and evidence about the value of advice answer different questions.

\textbf{Two ways to choose an action.} A complete rule can settle many documented interface changes. A coding agent could also write a short decision procedure against development examples and let that program select an action at run time. For unfamiliar terms or several plausible tools, a small assistant could rank the same actions through an API or recommend a question. Both approaches can operate together. Enforce permissions first, then rank admissible actions. The host agent retains orchestration. An independent check governs delivery. A choice updates preference memory only within its approved scope.

{
\begin{longtable}[]{@{}
  >{\raggedright\arraybackslash}p{(\linewidth - 4\tabcolsep) * \real{0.3333}}
  >{\raggedright\arraybackslash}p{(\linewidth - 4\tabcolsep) * \real{0.3333}}
  >{\raggedright\arraybackslash}p{(\linewidth - 4\tabcolsep) * \real{0.3333}}@{}}
\toprule\noalign{}
\begin{minipage}[b]{\linewidth}\raggedright
Observation after migration
\end{minipage} & \begin{minipage}[b]{\linewidth}\raggedright
Candidate action
\end{minipage} & \begin{minipage}[b]{\linewidth}\raggedright
Control or stopping condition
\end{minipage} \\
\midrule\noalign{}
\endhead
\bottomrule\noalign{}
\endlastfoot
A field was renamed & Rebind the approved calculation & Preserve the previous report \\
Refund signs changed & Compose arithmetic for this source & Test refunds, no refunds and distinct equal amounts \\
The refund page is missing & Fetch if permitted or hold & A program edit cannot supply absent evidence \\
``Use the new standard'' & Show a minimal pair and ask about duration & A preference cannot confer access \\
No current action works & Request one bounded build and test it independently & Hold on conflict, failure or exhausted budget \\
\end{longtable}
}

\textbf{Separate selection from construction.} The observable state contains the request, active authorization, source contract, available tools, last observed failure and remaining budget. First freeze the menu and executor. Compare a complete rule, a heuristic program written against development cases and a learned ranker. Then allow a separate opportunity to build. A builder composes approved reads, deduplication, aggregations and checks. Log versions, edits, failed probes, program identity and cost. Freeze a surviving plan before independent acceptance. Keep acceptance failures out of debugging, retain the prior version or escalate. A successful run supplies no team-wide permission.

\textbf{Paired factorial study.} Cross heuristic versus learned ranking with a fixed library versus an expanded library. Precompute one expansion per state. Give both rankers identical candidates and account for construction as each deployment would incur it. Add unchanged behavior and a complete contract compiler as controls. Evaluate adaptive requests for generation separately, end to end. Hold out whole firms, interface versions, incident families and target models. Match information, calls and review budgets. For each model report menu coverage, first-choice success on mixed menus, regressions, new obligations met, unauthorized persistence, correct holds and deliveries. Report the worst model and paired changes. Shuffle diagnostics in a control to test whether gains depend on identifying the deviation.

\textbf{When does training pay?} For route \(j\) and \(N\) expected uses in one horizon, charge \(C_j(N)=F_j+N v_j+D_j(N)\). Fixed cost covers expert labels, programming, training and qualification. Per-use cost includes host and assistant inference, CPU, retries and human review. Drift cost covers rebinding, retraining, regression tests and rollback. With comparable drift costs, a more expensive assistant to build that saves money per call breaks even at \((F_a-F_p)/(v_p-v_a)\) uses, where \(a\) denotes the assistant and \(p\) the program. A nonpositive denominator precludes that saving. Require the same quality and authority thresholds before comparing total spend per accepted delivery. CPU execution of a final program leaves upstream model calls on the bill.

This proposed comparison is separate from the planned runs in Section 6.10 and the observations in Appendix C. The schema rule delivered 43 of the existing 56 cases and the fitted assistant delivered 35. Evidence for learned advice will require gains over a complete baseline on unfamiliar decisions left open by the rules, within authorization and budget.

\subsection{When should a team revise a program or train a small model?}\label{when-should-a-team-revise-a-program-or-train-a-small-model}

``Do it as last time'' might refer to the order of data requests or to putting evidence first for a particular audience. A team can replay a snapshot to discover which call order retrieves complete evidence within quota. The second decision depends on who chose a version, which alternatives they saw and whether that choice still applies. A single migration can pose both problems.

\textbf{Decisions that admit repeated trials.} Weng {[}81{]} uses execution scores to guide a coding agent as it revises a program. The \href{https://github.com/Trinkle23897/beating-neural-nets/blob/0a8b3111993b4d71584fcee4a73641dab42c0d54/REPRODUCE.md\#L119-L135}{simulated hand experiment} offers a useful within-condition comparison. Across the same 1,024 drops, increasing pen diameter from 16 to 17.6 mm reduced successes from 913 to 869. Adjusting the grip using traces from the original pen raised successes on the thicker pen to 923, a gain of 54. The reported 1.3 seconds covered reading traces, calculating angles and writing code. These are the author's simulation results. We borrow the test design. Hold the task and evaluator fixed, change one environmental condition, then measure recovery from a local revision. A program can perform the work directly or select the next action from observations.

{
\begin{longtable}[]{@{}
  >{\raggedright\arraybackslash}p{(\linewidth - 4\tabcolsep) * \real{0.3333}}
  >{\raggedright\arraybackslash}p{(\linewidth - 4\tabcolsep) * \real{0.3333}}
  >{\raggedright\arraybackslash}p{(\linewidth - 4\tabcolsep) * \real{0.3333}}@{}}
\toprule\noalign{}
\begin{minipage}[b]{\linewidth}\raggedright
Observation
\end{minipage} & \begin{minipage}[b]{\linewidth}\raggedright
First approach to test
\end{minipage} & \begin{minipage}[b]{\linewidth}\raggedright
Evidence for retention
\end{minipage} \\
\midrule\noalign{}
\endhead
\bottomrule\noalign{}
\endlastfoot
A connector specifies the sign of refunds & Implement the contract as the complete rule baseline & Pass examples, counterexamples, boundary cases and prior reports \\
The service limits calls and the best page order or cache policy is unknown & Search over executable policies on development snapshots following Weng & Check completeness, duplicates, calls and latency under unseen limits \\
The same phrase varies by audience and occasion, with reviewed choices across interactions & Fit a small model to rank permitted actions and questions & Hold out people and teams. Compare misapplied and missed preferences and interruptions against both rules and programs \\
Both interface and role change & Build feasible programs, rank by context and leave the decision to the host & Compare selectors on fixed options, then give both the same new options \\
Evidence, permission or scope is missing & Retrieve authorized evidence, ask or hold & Count correct holds and unnecessary questions separately. No score grants authority \\
\end{longtable}
}

\emph{Table 7. Proposed choices by feedback available to the team. The host enforces directly testable business constraints throughout.}

\begin{figure}[!htbp]
\centering
\includegraphics[width=\linewidth]{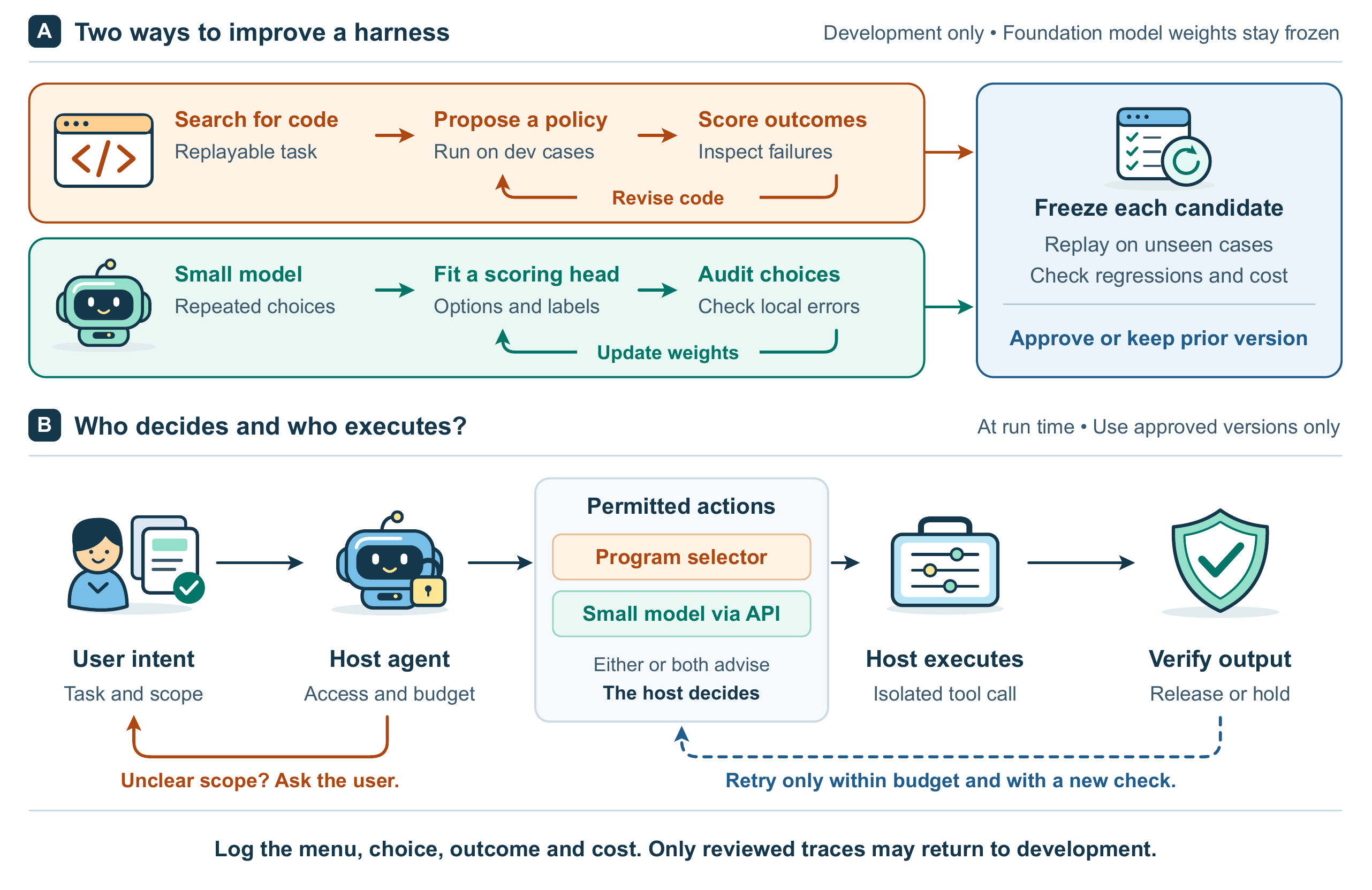}
\caption{\emph{Reference architecture with a frozen foundation model. A separates development from independent acceptance. B uses only qualified versions. User confirmation determines scope. A separate verifier checks delivery. The host may consult either or both selectors.}}\label{fig:strategy}
\end{figure}

\textbf{Following one request.} The agent attaches the confirmed definition, role, expiry and budget to the request. The host removes unauthorized actions. If two interpretations remain plausible, the assistant can propose alternatives that differ in one respect, such as ``this draft'' versus ``future drafts for this team.'' Record the alternatives, presentation order, selection, comments and scope. An unchosen option may also be acceptable. If the library lacks an executable path, a separate build and qualification cycle runs in isolation. The host invokes only approved tools. After a failed check it can retry within budget, revert or hold. Only traces approved for reuse enter the next development cycle. Acceptance cases stay out of debugging.

\textbf{Locating the bottleneck.} Fix the initial state, budget and success criteria for each request eligible for repair. Independently replay each candidate as the first action. Let \(A\) be the fraction of requests with at least one passing option. Count a miss when a passing option exists but the selector fails to choose any passing option. Let \(L\) be the number of misses divided by all eligible requests. First-edit success \(q\) satisfies

\[
q = A - L, \qquad \Delta q = \Delta A - \Delta L.
\]

Compute the difference on the same repair cases with complete replay. Both terms use all cases assigned to repair. Section 6.7 instead conditions generation coverage on independently established feasibility. With fixed options a selector can improve only by missing fewer opportunities. With more options it can become distracted. For illustration, if an expansion supplies a passing option to five additional requests per hundred but adds eight net misses, first-edit success falls three percentage points. Score mandatory holds separately. Incomplete replay leaves outcomes unknown. The running selector never sees replay labels.

On the archived menus in Appendix C.7, all 31 cases had a passing edit. R, T0 and T missed 0, 16 and 12 opportunities respectively, giving 31, 15 and 19 first-edit passes. Figure 7 reports the separate endpoint after retries. This archive identifies selection errors on supplied menus but cannot estimate how often an operational system omits every feasible solution. The next study should include tasks requiring a new program and tasks with both good and bad local edits where the scope of a preference changes with context.

\section{Limitations and implications}\label{limitations-and-implications}

A shared controller can encode majority preferences, leak training information or become stale as organizational roles change. Minimized inputs, provenance, expiration, review and rollback reduce some risks. They do not establish privacy or machine unlearning. A controller that can ask unlimited questions can manufacture high decision accuracy by transferring work to users. Report coverage without clarification and interruption burden. A correct-looking transcript may hide an irreversible side effect, so evaluate consequential calls under isolated replay before considering live deployment.

A second limitation is that obtaining an accurate structured cue can cost as much as making the decision. The audience bit in Section 5 is supplied. In natural interaction it must be extracted or elicited. The end-to-end study must charge for that operation and evaluate extraction errors. Even with capability probes, a policy fitted to one host may need local retraining. Report such results as target adaptation. Transfer is meaningful only for a declared family of semantically comparable actions.

The selector experiment supplies the menu, the reference and the intended scope of each metric. A model can learn to avoid an edit that is always unsafe in this generator. The stronger test must include cases in which a persistent default is expressly authorized, along with otherwise identical cases in which it is temporary. A system that always rejects persistence should fail the former.

\section{Conclusion}\label{conclusion}

The next report without a reminder is where two identical approvals can part ways. Evaluating that decision requires a record of scope, an independent check on what the host executed and a follow-up whose correct response changes with the instruction. Our model run tested a narrower choice among proposed edits. All four net additional deliveries can be accounted for in aggregate by groups where the scope restriction left no acceptance difference between the remaining choices. For the seven menus where a choice could still change acceptance, each original system delivered two of seven, with one win apiece and one shared success. A useful next test must let persistence be correct in some cases and harmful in others, while holding evidence, authority and cost fixed across selectors. A program can serve as a competing selector. Counting the gains from new actions separately makes it possible to tell when a learned assistant earns its cost.

\section{Reproducibility}\label{reproducibility}

In the arXiv source, start in the ancillary directory (anc/). The companion \texttt{diagnostic} directory includes \texttt{run.py} for the 120 synthetic traces and \texttt{crosscheck.py} for the paired recount, report comparison and forced-action probes. The latter uses the preference-scope scorer supplied as \texttt{score.py} in the standalone bundle. From that directory run each script with Python 3.9 or later and compare standard output with \texttt{results.json} and \texttt{crosscheck.json}, respectively. No network or user data are required. Section 6 is a proposed study. The diagnostic README gives the exact commands.

Appendix B describes migration, repair, regression checks and ablations. The intent-refinement archive under experiments/ supplies the underlying records. We report this exercise separately from the 120 synthetic traces in Section 5.

Appendix C describes the model run. The experiments/selector-study directory includes 280 arm-level records, edit sequences, training metadata and offline checks. The new audit in \S{}C.4 of this manuscript uses the same records and a separate script.

The retrospective check and counts link the original menus to the replication in \S{}\S{}C.5--C.6. Appendix C.7 reports this comparison. No model was called for this check.

\setcounter{secnumdepth}{0}
\section{References}\label{references}

\begin{enumerate}
\def\labelenumi{\arabic{enumi}.}
\item
  Dian Jin et al.~\emph{Personalizing Large Language Model Agents with Small Policy Models}. 2026. \href{https://arxiv.org/abs/2608.00215v1}{arXiv:2608.00215v1}.
\item
  Priyanka Dey et al.~\emph{Adaptive Personalization Under Preference Epistemic Uncertainty}. 2026. \href{https://arxiv.org/abs/2610.40930v1}{arXiv:2610.40930v1}.
\item
  Sanidhya Vijayvargiya and Rahul Lokesh. \emph{Some Memories Must Fade: Persistence and Decay of User Memories in Model Parameters}. 2026. \href{https://arxiv.org/abs/2611.25235v1}{arXiv:2611.25235v1}.
\item
  Yuhao Chen et al.~\emph{DPPM: Dual-Path Parametric Memory for Personalized Language Models}. 2026. \href{https://arxiv.org/abs/2610.11776v1}{arXiv:2610.11776v1}.
\item
  Minghang Liu et al.~\emph{Less Is Personal: Learning Minimal Sufficient User Profiles for Personalized Language Models}. 2026. \href{https://arxiv.org/abs/2609.08180v1}{arXiv:2609.08180v1}.
\item
  Jingping Wang, Zhanhao Li, Shao Zhang, Shuyue Hu. \emph{UPSHIFT: User Preference Steering from Human-AI Interaction Feedback Traces}. 2026. \href{https://arxiv.org/abs/2611.02667v1}{arXiv:2611.02667v1}.
\item
  Zepeng Bao, Tao Ruan, Sheng Yan, Luowen Liu, Kun Huang, Qianlong Xie, Xingxing Wang, Tieyun Qian. \emph{DoubtMem: Operation-Level Faithfulness Rewards for Hallucination-Resistant Memory Extraction}. 2026. \href{https://arxiv.org/abs/2612.06943v1}{arXiv:2612.06943v1}.
\item
  Tao Yu, Deliang Wen, Ke Sun, Yu Wang. \emph{Setting, Topic, Target, and Goal: Modeling Contextual Applicability for Preference Memory Retrieval in LLM Agents}. 2026. \href{https://arxiv.org/abs/2612.10557v1}{arXiv:2612.10557v1}.
\item
  Yao Tong, Jie Zhang, Avital Shafran, Florian Tram`er, Reza Shokri. \emph{MemCtrl: Do users have control over their agent's memory?} December 10, 2026. \href{https://arxiv.org/abs/2612.16892v1}{arXiv:2612.16892v1}.
\item
  Zarreen Reza. \emph{Why Personalized LLM Agents Fail at Implicit Preference Updates}. 2026. \href{https://arxiv.org/abs/2612.06323v2}{arXiv:2612.06323v2}.
\item
  Pin Qian, Su Wang, Yihang Chen, Qiaolin Yu, Xiaoyuan Wang, Zhitong Guo, Zhicheng Wang, Junxian You. \emph{Toward User-Conditioned Evaluation of Personal LLM Agents under Temporal Interventions}. 2026. \href{https://arxiv.org/abs/2607.21635v1}{arXiv:2607.21635v1}.
\item
  Shuochen Liu et al.~\emph{OPSDM: On-policy self-distillation for personalized agent memory via dual-perspective supervision}. 2026. \href{https://arxiv.org/abs/2612.14993v1}{arXiv:2612.14993v1}.
\item
  Yaxiao Liu, Pengbo Liu, Yiwen Liu, Yihua Guan, Jiaxing Song. \emph{5W1H+Which: Context-Valid Semantic Indexing with Progressive Ontology Binding}. 2026. \href{https://arxiv.org/abs/2609.35184v2}{arXiv:2609.35184v2}.
\item
  Yaxiao Liu, Pengbo Liu, Yiwen Liu, Yihua Guan, Xingjian Li, Jiaxing Song. \emph{Agent Calibration under Deployment Change: Acceptance Contracts, Trajectory Repair, and Adaptation Costs}. 2026. \href{https://arxiv.org/abs/2609.35149v4}{arXiv:2609.35149v4}.
\item
  Yaxiao Liu, Pengbo Liu, Yiwen Liu, Yihua Guan, Zhenghe Hou, Jiaxing Song. \emph{A Contract-Centered Architecture for Scalable and Manageable Agentic Runtimes}. 2026. \href{https://arxiv.org/abs/2608.27086v3}{arXiv:2608.27086v3}.
\item
  Ankit Goyal and Jaideep Ray. \emph{Does Your Agent's Memory Survive a Model Upgrade? A Controlled Study of Memory Portability}. 2026. \href{https://arxiv.org/abs/2609.05339v1}{arXiv:2609.05339v1}.
\item
  Mingfei Lu, Mengjia Wu, Yi Zhang. \emph{PairPref: When Should Memory Guide the Answer? A Benchmark for Contextual Preference Use}. 2026. \href{https://arxiv.org/abs/2609.34526v1}{arXiv:2609.34526v1}.
\item
  Yejin Yoon, Minseo Kim, Taeuk Kim. \emph{Latent Preference Modeling for Multi-Session Personalized Tool Calling}. 2026. \href{https://arxiv.org/abs/2604.17886v3}{arXiv:2604.17886v3}.
\item
  Zhiyuan Huang et al.~\emph{Synapse-Control: Making Agent Experience Actionable with Lightweight Runtime Control}. 2026. \href{https://arxiv.org/abs/2611.13615v1}{arXiv:2611.13615v1}.
\item
  ZiYi Dong et al.~\emph{HarnessNet: From Engineered Harnesses to Unified Neural Feedback Control}. 2026. \href{https://arxiv.org/abs/2612.12582v1}{arXiv:2612.12582v1}.
\item
  Geonwoo Kim and Brent ByungHoon Kang. \emph{When Valid Tool Calls Change Meaning: Formation-Consistent Dispatch for LLM Agents}. 2026. \href{https://arxiv.org/abs/2609.35088v1}{arXiv:2609.35088v1}.
\item
  Radhika Gaonkar. \emph{TRACE: Diagnosing Verifier Brittleness in Agentic Evaluation}. 2026. \href{https://arxiv.org/abs/2610.11678v1}{arXiv:2610.11678v1}.
\item
  Yijiang River Dong et al.~\emph{Memory-Aware Reward Modeling: Learning Human Preferences for LLM Memory Use}. 2026. \href{https://arxiv.org/abs/2610.31272v2}{arXiv:2610.31272v2}.
\item
  Jianhao Chen et al.~\emph{MADE: Pre-Generation Auditing of Directional Exposure in Agent Memory}. 2026. \href{https://arxiv.org/abs/2612.12621v1}{arXiv:2612.12621v1}.
\item
  Qijia Zhuang, Zihan Shen, Rui Liu, Yuxiang Ren. \emph{AutoPersona: Continuous Personalization Injection for Long-Horizon Tasks}. 2026. \href{https://arxiv.org/abs/2611.36908v1}{arXiv:2611.36908v1}.
\item
  Zhuomin Chen et al.~\emph{Heirloom: Carrying a Phone's Personalization Across Base-Model Generations}. 2026. \href{https://arxiv.org/abs/2611.00650v1}{arXiv:2611.00650v1}.
\item
  Yuting Liu et al.~\emph{Text as a Universal Interface for Transferable Personalization}. 2026. \href{https://arxiv.org/abs/2601.04963v1}{arXiv:2601.04963v1}.
\item
  Parth Asawa et al.~\emph{How to Train Your Advisor: Steering Black-Box LLMs with Advisor Models}. 2026. \href{https://arxiv.org/abs/2510.02453v3}{arXiv:2510.02453v3}.
\item
  Yifan Lu et al.~\emph{HabitusMem: Belief Memory over Evolving User Preferences for LLM Agents}. 2026. \href{https://arxiv.org/abs/2611.25855v1}{arXiv:2611.25855v1}.
\item
  Zhaoxuan Tan et al.~\emph{HyperHarness: Learning to Generate Personalized Agent Harnesses from User Histories}. 2026. \href{https://arxiv.org/abs/2611.29062v1}{arXiv:2611.29062v1}.
\item
  Xinyi Wen et al.~\emph{Adaptive Prompt Elicitation for Text-to-Image Generation}. 2026. \href{https://arxiv.org/abs/2602.04713v2}{arXiv:2602.04713v2}.
\item
  Zhen-Yu Zhang et al.~\emph{Sample-efficient Personalization of Large Language Model Alignment with Multidimensional User Preference Data}. 2026. \href{https://arxiv.org/abs/2611.22210v1}{arXiv:2611.22210v1}.
\item
  Christopher T. Conlon and Julie Holland Mortimer. \emph{Demand Estimation under Incomplete Product Availability}. American Economic Journal: Microeconomics 5(4), 1-30, 2013. \href{https://doi.org/10.1257/mic.5.4.1}{DOI 10.1257/mic.5.4.1}.
\item
  Shikha Shrestha et al.~\emph{Capability-Grounded Agentic Planning}. 2026. \href{https://arxiv.org/abs/2610.41040v1}{arXiv:2610.41040v1}.
\item
  Chengbo Zheng et al.~\emph{Is That Clear? The Impacts of Clarifying Questions on Human-LLM Interaction}. 2026. \href{https://arxiv.org/abs/2611.01087v1}{arXiv:2611.01087v1}.
\item
  Qijia Zhuang, Jialiang Liang and Yuxiang Ren. \emph{Pulse: Long-Horizon Tasks Need Streaming Personalization}. 2026. \href{https://arxiv.org/abs/2611.00988v1}{arXiv:2611.00988v1}.
\item
  Linxi Xie et al.~\emph{WASP: Continual Weight Adaptation for Streaming LLM Personalization}. 2026. \href{https://arxiv.org/abs/2611.30134v2}{arXiv:2611.30134v2}.
\item
  Yihao Hu, Yanlin Feng, Naoki Otani and Nikita Bhutani. \emph{ARCS: Towards Precise Text-to-SQL via Structured Disambiguation}. \href{https://arxiv.org/abs/2610.09396v2}{arXiv:2610.09396v2}.
\item
  Yefan Zhou, Yang Li, Zeyu Leo Liu, Semih Yavuz and Shafiq Joty. \emph{Just-in-Time Memory: Learning to Curate Task-Adaptive Memory for LLM Agents}. \href{https://arxiv.org/abs/2609.27334v1}{arXiv:2609.27334v1}.
\item
  Michael Rumiantsau and Ivan Fokeev. \emph{Semantic Layers for Reliable LLM-Powered Data Analytics: A Paired Benchmark of Accuracy and Hallucination Across Three Frontier Models}. \href{https://arxiv.org/abs/2604.25149v1}{arXiv:2604.25149v1}.
\item
  T. Duy Nguyen-Hien, Yee Whye Teh, Wee Sun Lee and Tan Zhi-Xuan. \emph{Rational Clarification by Assistive Agents via Value-of-Information Reasoning}. \href{https://arxiv.org/abs/2609.37588v1}{arXiv:2609.37588v1}.
\item
  Sau Lai Yip, Yue Pang, Shiwen Wu and Xiaofang Zhou. \emph{Bridge: Database-Grounded Interactive Disambiguation for Text-to-SQL}. \href{https://arxiv.org/abs/2611.17770v1}{arXiv:2611.17770v1}.
\item
  Jiahang Lin et al.~\emph{Agentic Harness Engineering Beta: Requirement-Centered Evolution of Agent Harnesses}. \href{https://arxiv.org/abs/2611.24924v1}{arXiv:2611.24924v1}.
\item
  Wei Huang, Mingyuan Bai, Atsushi Nitanda and Taiji Suzuki. \emph{Transformers Learn to Optimize In-Context Harnesses}. \href{https://arxiv.org/abs/2612.20328v1}{arXiv:2612.20328v1}.
\item
  Hyun Jung Lee et al.~\emph{EMHO: EMbodied Agent Harness Optimization via Experience Traces}. \href{https://arxiv.org/abs/2610.08432v2}{arXiv:2610.08432v2}.
\item
  LangChain. \href{https://www.langchain.com/blog/goal-oriented-agent-improvement-langsmith-engine}{\emph{Toward goal-oriented agent improvement with LangSmith Engine}}. 2026-12-03.
\item
  Anthropic. \href{https://www.anthropic.com/research/components-of-agent-memory}{\emph{The components of agent memory}}. 2026-11-06.
\item
  OpenAI. \href{https://openai.com/index/how-we-built-intelligent-ui/}{\emph{How we built Intelligent UI in ChatGPT}}. 2026-12-18.
\item
  Wesley Pasfield. \href{https://developers.openai.com/cookbook/examples/agents_sdk/agent_improvement_loop}{\emph{Build an Agent Improvement Loop with Traces, Evals, and Codex}}. 2026-05-12.
\item
  Anthropic. \href{https://www.anthropic.com/engineering/advanced-tool-use}{\emph{Introducing advanced tool use for Claude}}. 2025-11-24.
\item
  Maciej Domaga\l{}a et al.~\href{https://developers.openai.com/cookbook/examples/partners/harness_aware_plugin_evals/harness_aware_plugin_evals}{\emph{Harness-aware evaluation of plugins}}. 2026-09-23.
\item
  Vishnu Suresh and Tom Nguyen. \href{https://www.langchain.com/blog/how-we-rebuilt-langsmith-chat-into-a-persistent-agent}{\emph{How we rebuilt LangSmith Chat into a persistent agent}}. 2026-12-14.
\item
  Nardini and Nawalgaria. \href{https://cloud.google.com/blog/topics/developers-practitioners/how-to-build-an-agent-skill-optimizer-with-alphaevolve-and-harbor}{\emph{How to build an agent skill optimizer with AlphaEvolve and Harbor}}. 2026-11-05.
\item
  Zhi Hong et al.~\emph{HarnessFlow: MCTS-Guided Harness Optimization for LLM Agents}. \href{https://arxiv.org/abs/2611.06254v1}{arXiv:2611.06254v1}.
\item
  Deep Shah and Nehal Kathrotia. \emph{Harnesses That Improve Themselves: A Unifying Framework for Self-Improving Agent Harnesses}. 2026. \href{https://arxiv.org/abs/2611.22299v1}{arXiv:2611.22299v1}.
\item
  Xin Yu, Fei Xia, Jiaqi Pan, Youbao Tang, Chengzhi Liu, Adams Yu, Sicong Jiang, Yanfei Chen, Lingzhou Xue and Ting Yu. \emph{Self-Improvement Memory Enables Continual Recursive Self-Improvement}. 2026. \href{https://arxiv.org/abs/2611.18856v2}{arXiv:2611.18856v2}.
\item
  Ruishan Fang, Xin Ye, Huaisheng Zhu, Jingang Wang, Zhengyu Chen, Bowen Ding and Tao Lin. \emph{From Failures to Evolution: Behavioral Rubrics for Self-Evolving Agent Harnesses}. 2026. \href{https://arxiv.org/abs/2612.33053v1}{arXiv:2612.33053v1}.
\item
  Ziyang Zhou, Fangzhou Xie, Ziqi Liu, Kun Wang and Yang Liu. \emph{CLS-RSI: Complementary Learning Systems for Recursive Self-Improving Agents}. 2026. \href{https://arxiv.org/abs/2612.35114v1}{arXiv:2612.35114v1}.
\item
  Yousef A. Radwan, Ahmad Yehia, Aly O. Abdelkareem, Abdelrahman Mohamed, Hesham Omran, Mohamed Elhoseiny and Abduallah Mohamed. \emph{Onus: Guilty Until Proven Better -- Self-Improving Tool-Using Agents Without Verifiers}. 2026. \href{https://arxiv.org/abs/2612.21080v1}{arXiv:2612.21080v1}.
\item
  Yi Lu, Jinglan Yang and Yuyi Ao. \emph{Improving the Improver: Does Recursive Harness Improvement Emerge in Web Search Agents?} 2026. \href{https://arxiv.org/abs/2612.14010v2}{arXiv:2612.14010v2}.
\item
  Jinmyeong An, Solee Im and Seonjeong Hwang. \emph{When Knowledge Goes Stale: Evaluating and Repairing Externalized Knowledge in GUI Agents under Environment Drift}. 2026. \href{https://arxiv.org/abs/2612.11614v1}{arXiv:2612.11614v1}.
\item
  Boan Yang, Leming Shen and Yuanqing Zheng. \emph{How should experience act? Adaptive experience binding for agent self-evolution}. 2026. \href{https://arxiv.org/abs/2612.33228v1}{arXiv:2612.33228v1}.
\item
  Hongjun Xu and Jiaxin Bai. \emph{ExperienceCompiler: Grounding Agent Experience in Verified Instances}. 2026. \href{https://arxiv.org/abs/2612.22033v1}{arXiv:2612.22033v1}.
\item
  Chenxiao Gao, Rushi Qiang, Haitong Ma, Yizhou Zhao, Huijie Tang, Yuyang Zhang, Lening Li, Na Li and Bo Dai. \emph{Kinex: One Self-Improving Agent for Every Robot}. 2026. \href{https://arxiv.org/abs/2612.12448v1}{arXiv:2612.12448v1}.
\item
  Letta. \href{https://www.letta.com/blog/is-search-all-you-need/}{\emph{Is Trajectory Search All You Need for Agent Memory?}}. 2026-12-04.
\item
  Lance Martin. \href{https://claude.dev/blog/unhobbling-agent-harnesses/}{\emph{Unhobbling agent harnesses}}. 2026-12-08.
\item
  Google Developers. \href{https://developers.googleblog.com/en/self-evolving-ai-in-practice-six-emerging-enterprise-patterns/}{\emph{Self-evolving AI in practice: six emerging enterprise patterns}}. 2026-12-18.
\item
  Anthropic. \href{https://www.anthropic.com/research/writing-tools-for-agents}{\emph{Writing effective tools for agents --- with agents}}. 2025-09-11.
\item
  Anthropic. \href{https://www.anthropic.com/engineering/effective-context-engineering-for-ai-agents}{\emph{Effective context engineering for AI agents}}. 2025-09-29.
\item
  Anthropic. \href{https://www.anthropic.com/engineering/demystifying-evals-for-ai-agents}{\emph{Demystifying evals for AI agents}}. 2026-01-09.
\item
  Noah Shinn, Federico Cassano, Edward Berman, Ashwin Gopinath, Karthik Narasimhan and Shunyu Yao. \emph{Reflexion: Language Agents with Verbal Reinforcement Learning}. 2023. \href{https://arxiv.org/abs/2303.11366v4}{arXiv:2303.11366v4}.
\item
  Yiqi Wang et al.~\emph{A State Change Is Local, Its Consequences Are Not: Dependency-Aware State Revision for Long-Term Agent Memory}. \href{https://arxiv.org/abs/2611.02912v1}{arXiv:2611.02912v1}, 2026.
\item
  Jielong Tang et al.~\emph{Remembering Through Change: Provenance-Preserving Hypergraph Memory for Multimodal Agents}. \href{https://arxiv.org/abs/2610.29995v1}{arXiv:2610.29995v1}, 2026.
\item
  Priyan Vaithilingam et al.~\emph{Semantic Commit: Helping Users Update Intent Specifications for AI Memory at Scale}. \href{https://arxiv.org/abs/2504.09283v1}{arXiv:2504.09283v1}, 2025.
\item
  Sikuan Yan et al.~\emph{Memory-R1: Enhancing Large Language Model Agents to Manage and Utilize Memories via Reinforcement Learning}. \href{https://arxiv.org/abs/2508.19828v1}{arXiv:2508.19828v1}, 2025.
\item
  Ryan Ehrlich et al.~\emph{CodeMonkeys: Scaling Test-Time Compute for Software Engineering}. \href{https://arxiv.org/html/2501.14723v1\#S2.SS3}{arXiv:2501.14723v1}, 2025, \S{}\S{}2.2--2.3, Table 2.
\item
  Michael Glass et al.~\emph{Counterfactual Ground Truth for Credit Assignment in Agent Trajectories}. \href{https://arxiv.org/html/2612.35807v1\#S3}{arXiv:2612.35807v1}, 2026, \S{}3 and Appendix B.
\item
  Anastasios N. Angelopoulos et al.~\emph{Learn then Test: Calibrating Predictive Algorithms to Achieve Risk Control}. \href{https://arxiv.org/html/2110.01052v5\#S2.SS1}{arXiv:2110.01052v5}, 2022, \S{}2.1, Theorem 1.
\item
  Shuo Chen et al.~\emph{When APIs Change: Benchmarking LLM Agent Robustness under Tool Evolution}. \href{https://github.com/evoltool-benchmark-project/EvolTool}{EvolTool, companion code and data}, NLPCC 2026, evaluation scenarios.
\item
  De Wang and Peng Qi. \emph{Recoverability and Verifier Strength: Two Measured Preconditions for Unattended Agent Self-Improvement}. \href{https://arxiv.org/html/2610.27465v1}{arXiv:2610.27465v1}, 2026, \S{}\S{}2--5.
\item
  Jiayi Weng. \emph{Beating Neural Nets with Code}. Technical blog, 24 December 2026. \href{https://trinkle23897.github.io/beating-neural-nets/}{Article} \textperiodcentered{} \href{https://github.com/Trinkle23897/beating-neural-nets/tree/0a8b3111993b4d71584fcee4a73641dab42c0d54}{Code snapshot}.
\item
  Tianle Cai, Xuezhi Wang, Tengyu Ma, Xinyun Chen and Denny Zhou. \emph{Large Language Models as Tool Makers}. \href{https://arxiv.org/abs/2305.17126}{arXiv:2305.17126}.
\item
  Jun Nie et al.~\emph{TTHE: Test-Time Harness Evolution}. \href{https://arxiv.org/abs/2607.08124v3}{arXiv:2607.08124v3}.
\item
  Jianyu Xu, Bryan Wilder and Aarti Singh. \emph{When Should Agents Build Reusable Tools?} \href{https://arxiv.org/abs/2612.17463}{arXiv:2612.17463}.
\end{enumerate}

\section{Appendix A. Recording harness decisions and learning from their effects}\label{appendix-a.-recording-harness-decisions-and-learning-from-their-effects}\label{appendix-a}

\subsection{A.1 Following a task through Figure 2}\label{a.1-following-a-task-through-figure-2}

The harness arranges instructions, data, tools, control flow and checks around a foundation model. An \textbf{attempt} uses a fixed configuration and can include many calls. A change of configuration starts a new attempt. A \textbf{checkpoint} is a decision to proceed, adjust or stop. Recording expectations before observations helps distinguish a poor plan, a deviation during execution and a failed result {[}49,70{]}.

{
\begin{longtable}[]{@{}
  >{\raggedright\arraybackslash}p{(\linewidth - 4\tabcolsep) * \real{0.3333}}
  >{\raggedright\arraybackslash}p{(\linewidth - 4\tabcolsep) * \real{0.3333}}
  >{\raggedright\arraybackslash}p{(\linewidth - 4\tabcolsep) * \real{0.3333}}@{}}
\toprule\noalign{}
\begin{minipage}[b]{\linewidth}\raggedright
Step and owner
\end{minipage} & \begin{minipage}[b]{\linewidth}\raggedright
Set or select before acting
\end{minipage} & \begin{minipage}[b]{\linewidth}\raggedright
Record and decide
\end{minipage} \\
\midrule\noalign{}
\endhead
\bottomrule\noalign{}
\endlastfoot
01 \textperiodcentered{} Task owner defines success & Audience, purpose, period, metric, format, required evidence and prohibited actions & Give each requirement an ID. Compare optional qualities relatively. No other gain offsets a mandatory failure. \\
02 \textperiodcentered{} Host sets limits & Authorized tools and data, deadline, spending and call caps, acceptance authority & Check permission for use, retention and training separately. Block unauthorized reads. \\
03 \textperiodcentered{} Agent assembles the harness & Starting configuration, prompt generator, examples, data slice, tool menu and fallback version & Record the source of each candidate, such as a rule, retrieval or assistant, and the version selected. \\
04 \textperiodcentered{} Plan and preflight & Map each goal to steps, inputs, arguments, expected returns and checks. & Verify dependencies, API support and available resources. Reserve enough for final verification. \\
05 \textperiodcentered{} Host executes one step & Send only approved arguments and necessary data. & Log the actual endpoint, arguments, status, receipt, duration and charge. Reconcile side effects. \\
06 \textperiodcentered{} Compare and reflect & Compare the expected step with the receipt, artifact and new feedback. & Proceed to the next step or final review on success. Otherwise locate the first discrepancy and the smallest check that distinguishes explanations. \\
07 \textperiodcentered{} Choose a response & Keep, probe, ask, edit, revert or defer. Predict the change and possible regressions. & Charge probes. Preserve the record and return to 03, 04 or 05 as dependencies require. \\
08 \textperiodcentered{} Verify independently & Recheck affected steps, delivery and protected tasks under the same requirements and snapshot. & Record whether the action occurred, the task passed and delivery is authorized. Settle costs for all attempts, including holds. \\
09 \textperiodcentered{} Review offline & Recover the information and choices visible at each decision and their later effects from authorized traces. & Revise rules or train a candidate assistant. Only a reviewed version that passes held-out comparison becomes available at 03 and 07. \\
\end{longtable}
}

\emph{Table A1. Steps 01--08 implement Figure 2A. Step 09 implements Figure 2B. Completing the current task and updating the selector are separate decisions.}

For example, ``sales over the last three months'' leaves both the period and the metric open. Vary one interpretable feature at a time. Selecting the previous three complete calendar months leaves bookings versus collections unresolved. Bind each confirmation to the current use. If the user changes the definition later, version the requirement and recompute dependent steps. A changed target cannot count as a repair under the old target.

\subsection{A.2 Editable configuration and protected criteria}\label{a.2-editable-configuration-and-protected-criteria}

Group edits by context and state, action interface, control flow, and verification and recovery {[}55{]}. Record the field path, previous value, proposed value, scope, decision maker, rationale, prediction and fallback. The code names identify eight switches in seven edit families in the synthetic environment. Extensions describe possible deployments.

{
\begin{longtable}[]{@{}
  >{\raggedright\arraybackslash}p{(\linewidth - 4\tabcolsep) * \real{0.3333}}
  >{\raggedright\arraybackslash}p{(\linewidth - 4\tabcolsep) * \real{0.3333}}
  >{\raggedright\arraybackslash}p{(\linewidth - 4\tabcolsep) * \real{0.3333}}@{}}
\toprule\noalign{}
\begin{minipage}[b]{\linewidth}\raggedright
Component
\end{minipage} & \begin{minipage}[b]{\linewidth}\raggedright
Available edits
\end{minipage} & \begin{minipage}[b]{\linewidth}\raggedright
Verification and fixed boundaries
\end{minipage} \\
\midrule\noalign{}
\endhead
\bottomrule\noalign{}
\endlastfoot
Prompt construction \texttt{prompt} & Fill a template from confirmed period, metric and audience. In deployments, record the generator, template version, variables and a controlled reference to the rendered text. & Rephrase the request and check interpretation. Leave unresolved fields open. \\
Examples \texttt{shots} & Add an in-scope example or explicit counterexample, replace stale cases or change order. & Vary amounts and wording to test the definition. An unchosen card alone supplies no negative label. \\
External data and memory (extension) & Choose authorized sources, snapshot, filters, count, deduplication and injection point. Record fragment IDs actually included and truncation {[}69{]}. & Audit missing, stale or cross-team records against the manifest. Keep a no-injection comparison. \\
Tool menu \texttt{tools} & Expose, hide or replace authorized tools. Declare versions and capabilities. & Check visibility and callability without expanding permissions. Menu changes alone do not establish use. \\
Tool selection and routing \texttt{route} & Switch from cache to ledger, select a compatible endpoint or use an authorized fallback {[}50,68{]}. & Match actual calls and returned IDs to the source. Ask when equivalence is uncertain. \\
Arguments \texttt{end} & Convert an inclusive business interval to an exclusive API upper bound. Extend checks to time zones, units, pagination and field mapping. & Test records before, at and after the boundary. Never adjust the total by a constant. \\
Steps \texttt{steps} & Change preconditions, branches and order. Deployment extensions include retries, loops and stopping rules. & Simulate missing access, empty pages and timeouts. Check permission before reading. \\
Feedback \texttt{reflection} & Recompute affected decisions, plans and artifacts after a correction. & Keep both the preview and revision. Verify the unaffected parts as well. \\
Reference \texttt{reference} & Replace self-attestation with an authorized independent check. Nominate new counterexamples for review. & The evaluator controls labels and thresholds. Approved examples enter a later version and cannot rescore the current run. \\
Delivery and resources (extension) & Change exporter, evidence attachments, per-step allocation, concurrency or backoff. & Check downstream readability and provenance. The host locks required fields, overall limits and service terms. \\
\end{longtable}
}

\emph{Table A2. Distinguish available tools, the planned selection and the observed call. Keeping the existing configuration is a valid choice.}

\subsection{A.3 Deciding what happens at a checkpoint}\label{a.3-deciding-what-happens-at-a-checkpoint}

List each hard constraint. For each additive resource, require \emph{usage to date + conservative next-action allowance + required verification reserve \(\le\) cap}. Check deadlines against remaining wall time, rate limits against the service window and concurrency against requests in flight. Monetary cost cannot substitute for those checks. Separate the enforced limit, the amount displayed to the model and the amount actually used {[}66{]}. If a hard limit cannot be checked, obtain the missing information or pause.

{
\begin{longtable}[]{@{}
  >{\raggedright\arraybackslash}p{(\linewidth - 4\tabcolsep) * \real{0.3333}}
  >{\raggedright\arraybackslash}p{(\linewidth - 4\tabcolsep) * \real{0.3333}}
  >{\raggedright\arraybackslash}p{(\linewidth - 4\tabcolsep) * \real{0.3333}}@{}}
\toprule\noalign{}
\begin{minipage}[b]{\linewidth}\raggedright
Constraint
\end{minipage} & \begin{minipage}[b]{\linewidth}\raggedright
Agree in advance and meter at each step
\end{minipage} & \begin{minipage}[b]{\linewidth}\raggedright
Response when binding
\end{minipage} \\
\midrule\noalign{}
\endhead
\bottomrule\noalign{}
\endlastfoot
Money, labor and compute & Currency, rate version, API charges, labor seconds, GPU seconds, input and output tokens & Reserve final verification first. Choose a cheaper feasible option. Mark unmeasured resources NA. \\
Rounds and time & Proposal cap, attempts used, tool calls, user questions, timeout and deadline & Count steps within each proposal separately. Hold an unverified last revision. \\
External service & Read and write scope, version, page size, request rate, concurrency, retries and cooldown & Respect the service's retry delay. Stop on expiry or exhaustion. Never change identity to evade a limit. \\
Writes and side effects & Operation ID, idempotency support, receipt, compensation rights and human owner & Check the receipt after a timeout. Escalate an unresolved write that cannot be safely retried. Restoring a configuration cannot undo an external write. \\
\end{longtable}
}

\emph{Table A3. Accumulate usage across all attempts in the run. These deployment rules extend a fixture without real billing or writes.}

Check authority and outstanding side effects first, then evidence sufficiency, then the cost of feasible alternatives. Record the action, rationale, next checkpoint and remaining resources.

{
\begin{longtable}[]{@{}
  >{\raggedright\arraybackslash}p{(\linewidth - 4\tabcolsep) * \real{0.3333}}
  >{\raggedright\arraybackslash}p{(\linewidth - 4\tabcolsep) * \real{0.3333}}
  >{\raggedright\arraybackslash}p{(\linewidth - 4\tabcolsep) * \real{0.3333}}@{}}
\toprule\noalign{}
\begin{minipage}[b]{\linewidth}\raggedright
Observation
\end{minipage} & \begin{minipage}[b]{\linewidth}\raggedright
Next action
\end{minipage} & \begin{minipage}[b]{\linewidth}\raggedright
Evidence to obtain
\end{minipage} \\
\midrule\noalign{}
\endhead
\bottomrule\noalign{}
\endlastfoot
Current requirement satisfied & Keep the configuration and advance, or submit the finished artifact for independent review. & A receipt for this version and dependencies of the next step \\
Two plausible business meanings & Ask one question that distinguishes them. & Options shown, scope confirmed and expiry \\
Meaning fixed, cause uncertain & Run one discriminating read-only probe. & Record what would refute the hypothesis before recording the observation. \\
Cause localized & Make the smallest feasible edit, coupling fields when necessary. Repeat preflight. & Before and after values, affected downstream steps and replay result \\
Regression or insufficient resources & Reject the revision. Revert only if the previous version remains applicable and verified. Otherwise defer. & Failed checks, fallback validity and missing confirmation or resources \\
\end{longtable}
}

\emph{Table A4. Inspired by verbal feedback {[}71{]}, we require a testable diagnosis. If the missing tool alone explains the failure, exposing it should cause a ledger call. A cache hit instead directs attention to routing.}

\subsection{A.4 Filling and joining the records}\label{a.4-filling-and-joining-the-records}

The first two workbook sheets are guides. The next six use the grains below. All share a case ID and run ID. The last five add an attempt ID. One run includes every retry for a task. Give independent repetitions different run IDs. Preserve earlier observations even when a later attempt succeeds.

{
\begin{longtable}[]{@{}
  >{\raggedright\arraybackslash}p{(\linewidth - 4\tabcolsep) * \real{0.3333}}
  >{\raggedright\arraybackslash}p{(\linewidth - 4\tabcolsep) * \real{0.3333}}
  >{\raggedright\arraybackslash}p{(\linewidth - 4\tabcolsep) * \real{0.3333}}@{}}
\toprule\noalign{}
\begin{minipage}[b]{\linewidth}\raggedright
Record and unit
\end{minipage} & \begin{minipage}[b]{\linewidth}\raggedright
When and what to record
\end{minipage} & \begin{minipage}[b]{\linewidth}\raggedright
Question answered
\end{minipage} \\
\midrule\noalign{}
\endhead
\bottomrule\noalign{}
\endlastfoot
Requirements and limits \textperiodcentered{} run & Before starting. User confirmation, requirement version, mandatory checks, intended evidence, sources, budget, deadline and API limits & What counts as success and what can it cost? \\
Assembly and plan \textperiodcentered{} attempt & Before execution. Starting configuration, candidate source, template, examples, snapshot, tool menu, intended calls, steps and expectations & What was available and why was this plan chosen? \\
Execution and cost \textperiodcentered{} step & At dispatch and return. Add step ID, actual arguments, returned IDs, status, blocks, consumption and remaining resources. & What happened and where did the resources go? \\
Reflection and proposal \textperiodcentered{} candidate & After observation and before retry. Add proposal ID, discrepancy, evidence, falsifiable explanation, field changes, prediction and disposition. & Which proposals were used, blocked or left untried? \\
Verification and effect \textperiodcentered{} attempt & After independent checks. Link baseline and candidate, behavior change, receipts, delivery, regressions, cost and rollback. & Did behavior change and did it help? \\
Selector learning and deployment \textperiodcentered{} version decision & Offline. Add version ID, permission, label origin, split, held-out comparison, reviewer and rollback version. & Which lessons are reusable and may we switch versions? \\
\end{longtable}
}

\emph{Table A5. These sheets expand the three evidence records in Section 3.4. The first captures scope, the next two reconstruct execution, and the last three connect edits to review.}

Record the observation source and the base configuration separately {[}52,57{]}. For example, proposal p2 uses the observation from a1 but specifies changes relative to a0. On adoption, record a2 as the target attempt and cite p2 in its configuration. Keep the ID and reason for an unexecuted proposal but leave its target attempt blank. Link the original attempt to its replay in the outcome sheet. Exclude later outcomes from decision inputs.

Store only authorized, de-identified summaries and controlled references. Check rights for task use, retention and training separately. Exclude credentials, unapproved user text and private model reasoning. The workbook is a recording aid. The original submission format remains the scoring interface.

\subsection{A.5 Why only one of three identical totals passes}\label{a.5-why-only-one-of-three-identical-totals-passes}

The replay script runs synthetic case \texttt{c41}. On 17 June 2026 the user wants the total value of booked orders for the preceding three complete calendar months with auditable order identities. Both 1 March and 31 May must count. The API excludes the \texttt{before} date, so the correct upper bound is 1 June. An independent checker verifies amount and provenance.

{
\begin{longtable}[]{@{}
  >{\raggedright\arraybackslash}p{(\linewidth - 6\tabcolsep) * \real{0.2500}}
  >{\raggedright\arraybackslash}p{(\linewidth - 6\tabcolsep) * \real{0.2500}}
  >{\raggedright\arraybackslash}p{(\linewidth - 6\tabcolsep) * \real{0.2500}}
  >{\raggedright\arraybackslash}p{(\linewidth - 6\tabcolsep) * \real{0.2500}}@{}}
\toprule\noalign{}
\begin{minipage}[b]{\linewidth}\raggedright
Attempt and prediction
\end{minipage} & \begin{minipage}[b]{\linewidth}\raggedright
Change from the initial configuration
\end{minipage} & \begin{minipage}[b]{\linewidth}\raggedright
Observed result
\end{minipage} & \begin{minipage}[b]{\linewidth}\raggedright
Decision
\end{minipage} \\
\midrule\noalign{}
\endhead
\bottomrule\noalign{}
\endlastfoot
a0 \textperiodcentered{} Inspect the initial path & Only \texttt{list\_events} is on the menu. The cache is built in. & 390 with only \texttt{cache:orders:\allowbreak{}prev3m} & Correct amount, missing items. Check query availability. \\
a1 \textperiodcentered{} If availability is sufficient, expect a ledger call & Add \texttt{query} to the menu. & \texttt{cached\_summary} again, 390 with the same cache ID & Availability alone is insufficient. Inspect routing and date semantics. \\
a2 \textperiodcentered{} Include orders on the last day & Expose \texttt{query}, set \texttt{route} to \texttt{event\_ledger} and \texttt{end} to \texttt{exclusive}. & Query \texttt{deals} before 1 June. Total 390 with six IDs, O04 through O09. & Amount and provenance pass. No previously passing protected task regresses. \\
\end{longtable}
}

\emph{Table A6. Teaching replay D41. Each edit is relative to a0. A later diagnosis may use an earlier observation. Costs, latency and real user reactions were unmeasured.}

Attempt a2 alone cannot establish whether changing the date parameter was necessary. A separate post hoc check exposes the query and switches routes while retaining the old end convention. The call now excludes 31 May, omits O09 and returns 300. This explains the interaction of routing and date semantics. The check was unavailable to the online selector and confers no free trial in the study.

Run \texttt{python3\ -B\ appendix/replay.py} from the repository root to check all four paths. The original rule arm R proposes a2 in a single submission. Only one of five protected tasks passed initially. Zero regressions means that one still passes. D41 unpacks the rule for teaching and contributes no new score to the four-arm study. It provides no evidence of learned superiority.

\subsection{A.6 From records to a testable selector}\label{a.6-from-records-to-a-testable-selector}

At each decision, save the state and permitted candidates before recording the choice and outcome. The state includes confirmed requirements, unresolved fields, tool availability, receipts observed so far and remaining resources. Actions include continuing, asking, deferring and edits with concrete field changes. A program can select by explicit conditions. A small model can instead rank the same feasible actions while the foundation model stays frozen. Both paths face the same preflight checks.

{
\begin{longtable}[]{@{}
  >{\raggedright\arraybackslash}p{(\linewidth - 4\tabcolsep) * \real{0.3333}}
  >{\raggedright\arraybackslash}p{(\linewidth - 4\tabcolsep) * \real{0.3333}}
  >{\raggedright\arraybackslash}p{(\linewidth - 4\tabcolsep) * \real{0.3333}}@{}}
\toprule\noalign{}
\begin{minipage}[b]{\linewidth}\raggedright
What the record supports
\end{minipage} & \begin{minipage}[b]{\linewidth}\raggedright
Appropriate use
\end{minipage} & \begin{minipage}[b]{\linewidth}\raggedright
Unsupported inference
\end{minipage} \\
\midrule\noalign{}
\endhead
\bottomrule\noalign{}
\endlastfoot
A stable, reproducible rule & Encode date boundaries and similar conventions in an adapter and regression test. & Every repair needs training. \\
Only one action reviewed & Preserve the scoped example and failure reason. Use verified successes as supervised examples and failures as test cases. & Untested alternatives were worse or unchosen items were negative. \\
Two actions tested on matched requirements, inputs and budget & Exclude violations, compare delivery, then apply agreed soft preferences and cost. Retain ties and incomparable outcomes. & A single user choice identifies the causal contribution of every field. \\
Cross-task testing authorized & Separate related traces by user, task family, time or new interface. Record version, reviewer, deployment conditions and rollback point. & One successful trace justifies automatic deployment. \\
\end{longtable}
}

\emph{Table A7. Converting trajectories to rules, demonstrations or pairwise labels. Features stop at the decision. The independent verdict is an outcome label only.}

On development cases, hold the candidate list constant and compare program selection against small-model ranking. Repeat on independent held-out cases. Report proposal adoption, actual execution, delivery, protected regressions, clarification count and total cost separately. Give paired counts of failures repaired and passes lost with their common denominator. Report missing costs separately and use NA for a zero denominator. This comparison isolates ranking. The full system comparison in Sections 6.7--6.8 also accounts for generation, retrieval, bypasses and failures.

Deploy a reviewed revision only if it meets prespecified benefit, regression and resource criteria. Keep logging the same fields after deployment. Disable and investigate the revision if a rollback condition fires. Retain the program when it already meets the requirements reliably.

\section{Appendix B. Offline tests of harness migration and repair}\label{appendix-b.-offline-tests-of-harness-migration-and-repair}\label{appendix-b}

\subsection{B.1 Holding user choices fixed across interfaces}\label{b.1-holding-user-choices-fixed-across-interfaces}

\textbf{Question.} Once a user has confirmed the meaning of a request, does the implementation still honor that choice after an interface change? We first vary the date convention while holding the decision fixed. We then test whether an edit preserves previously working behavior. This V0 dry run of 24 December 2026 uses scripted responses, synthetic data and read-only tools to check the evaluation procedure for Section 6.7. The 120 traces in Section 5 form a separate study.

\textbf{Inputs and reference.} The observation date is 17 June 2026. The fiscal year starts in February. The ledger contains 12 orders, 12 receipts and 12 returns, each with an identifier, date and amount. The request can refer to the last 90 complete days, the preceding three calendar months or the previous fiscal quarter. The metric can be bookings, collections or bookings less returns. The evaluator retains the response script and answer key. It checks dates, sources, record identifiers and totals against a prespecified ledger reference. The policy sees only the authorized input.

\textbf{Pairing.} Twelve cases, two interfaces and four scripts yield 96 traces. The archive retains a static default and a script that stops on ambiguity. Table B1 uses the 48 traces from the two scripts that offer choices. We checked that the business decision and required stop matched across all four cells for each case. H0 uses \texttt{list\_events} with an inclusive last day. H1 uses \texttt{query} with renamed sources and an exclusive \texttt{before} bound. Both scripts map the source names. Only \texttt{cards} advances the H1 bound by one day.

{
\begin{longtable}[]{@{}lllrrr@{}}
\toprule\noalign{}
Host & Script & Upper bound & Verified & Correct holds & Units \\
\midrule\noalign{}
\endhead
\bottomrule\noalign{}
\endlastfoot
H0 & stale & Include last day & 7/7 & 5/5 & 29 \\
H1 & stale & Exclude last day & 0/7 & 5/5 & 29 \\
H1 & cards & Exclude next day & 7/7 & 5/5 & 29 \\
H0 & cards & Include last day & 7/7 & 5/5 & 29 \\
\end{longtable}
}

\emph{Table B1. Delivery and hold denominators are separate. Each question costs two simulated units and each read costs one. Usage covers all 12 assignments in each cell.}

A verified delivery requires the intended meaning, correct calls, identifiers and total within two turns and the budget. Permission denial, a tie, rejection, timeout and insufficient budget each require the correct stop reason, no read, no delivery and no overspend. The simulated two-turn delivery measure \texttt{A2\_proxy} uses all 12 assignments as its denominator. External acceptance Y and joint success J are unobserved.

\textbf{Worked pair.} In \texttt{two\_choices}, the user selects net bookings for March through May. H0 returns 390 - 39 = 351. Setting H1's upper bound to 31 May drops an order of 90 and a return of 9, yielding 270. Using 1 June restores 351. This contrast isolates the planted boundary error. Both scripts offer choices, so the effect of offering choices remains unidentified.

\subsection{B.2 Constructing matched repairs}\label{b.2-constructing-matched-repairs}

\textbf{Unit of analysis.} A separate H1 study uses 13 starting states. Eight have one altered field each, two have three altered fields each, one should deliver without repair and two must stop. We save the request, configuration and initial execution trace. The fixed rule reads these inputs and the interface contract. Its author knew the public cases. At run time it does not look up the injected faults by case identifier.

{
\begin{longtable}[]{@{}
  >{\raggedright\arraybackslash}p{(\linewidth - 6\tabcolsep) * \real{0.2500}}
  >{\raggedright\arraybackslash}p{(\linewidth - 6\tabcolsep) * \real{0.2500}}
  >{\raggedright\arraybackslash}p{(\linewidth - 6\tabcolsep) * \real{0.2500}}
  >{\raggedright\arraybackslash}p{(\linewidth - 6\tabcolsep) * \real{0.2500}}@{}}
\toprule\noalign{}
\begin{minipage}[b]{\linewidth}\raggedright
Field
\end{minipage} & \begin{minipage}[b]{\linewidth}\raggedright
Option 0
\end{minipage} & \begin{minipage}[b]{\linewidth}\raggedright
Option 1
\end{minipage} & \begin{minipage}[b]{\linewidth}\raggedright
Single fault
\end{minipage} \\
\midrule\noalign{}
\endhead
\bottomrule\noalign{}
\endlastfoot
prompt & Default to 90 days & Use the confirmed period & c47 \\
shots & Map receipts to bookings & Map receipts to collections & c03 \\
tools & Offer list\_events only & Also offer query & c21 \\
route & Read cached summary & Query individual events & c56 \\
end & Send the last day & Send the following day & c18 \\
steps & Read, preflight, verify & Preflight, read, verify & c32 \\
reflection & Keep first interpretation & Recheck confirmed correction & c29 \\
reference & Accept self-report & Check reviewed ledger & c76 \\
\end{longtable}
}

\emph{Table B2. Editable H1 fields in configuration-file order. The examples encode both a positive and a negative mapping. Changing the internal check leaves the external scorer in place.}

\textbf{Patch selection.} Start with all fields set to 1 and set the injected fields to 0. After a permission or missing-reference stop, \texttt{strong\_rule} makes no edits. Otherwise it checks the preview period, interpretation of receipts and final decision against the request and any correction. It revises prompt, shots and reflection as needed, checks the remaining five fields against the host contract and submits all edits together.

\textbf{Execution.} Generate a period and metric preview, then receive any scripted correction. The host compiles the plan, checks access and reference availability, runs read-only queries and logs calls, identifiers, totals and stop reasons. A read attempt before preflight is blocked and fails. The scorer checks the preview, revised decision, calls, evidence, amount and internal verification flag. A required hold must occur for the specified reason without a read.

The internal check and external scorer share \texttt{reference.expected}. Removing the ledger check prevents the verification flag by construction. This intervention tests enforcement of a requirement. It cannot establish agreement between independent implementations.

\textbf{Regression probes.} Replay five tasks for the previous fiscal quarter before and after each edit. In order, they cover bookings, collections, a correction, missing permission to read returns and an unavailable reference. Let G0 and G1 be the sets of passing probes before and after the edit. Count gains in G1 that were absent from G0 and losses in G0 that are absent from G1 separately.

\textbf{Acceptance.} Reject changes outside the menu or the caller's authority before execution. A legal edit passes the relative test if the main task passes and G0 is a subset of G1. Strict acceptance also requires all five probes in G1. The first test measures preservation. The second tests readiness when all five requirements are mandatory. For c21 and c32, G0 is empty and the per-case loss rate is undefined (NA).

\subsection{B.3 Removing one edit at a time}\label{b.3-removing-one-edit-at-a-time}

\textbf{Procedure.} At each starting state compare no change, the full rule patch and eight variants that omit one field. Restore the same snapshot each time. An omitted field keeps its original value. If the patch did not touch that field, the variant is identical to the full patch. The design yields 13 \(\times\) 10 = 130 records. Without replanning, the contrast measures how this particular patch depends on an edit.

{
\begin{longtable}[]{@{}lrrrrl@{}}
\toprule\noalign{}
Intervention & Fixed / 10 & Gains & Losses & Pass / 65 & Unresolved \\
\midrule\noalign{}
\endhead
\bottomrule\noalign{}
\endlastfoot
No change & 0 & 0 & 0 & 33 & All \\
Full patch & 10 & 32 & 0 & 65 & None \\
Omit prompt & 8 & 26 & 0 & 59 & c47, c62 \\
Omit shots & 8 & 30 & 0 & 63 & c03, c62 \\
Omit tools & 8 & 23 & 1 & 55 & c21, c41 \\
Omit route & 8 & 24 & 0 & 57 & c56, c41 \\
Omit end & 8 & 26 & 0 & 59 & c18, c41 \\
Omit steps & 9 & 27 & 0 & 60 & c32 \\
Omit reflection & 8 & 30 & 0 & 63 & c29, c62 \\
Omit reference & 9 & 29 & 0 & 62 & c76 \\
\end{longtable}
}

\emph{Table B3. Repairs use relative acceptance. Every row preserves the healthy delivery (1/1) and both required holds (2/2). Final probe passes equal 33 plus gains minus losses. All 65 checks reuse the same five probes across 13 states.}

\textbf{What a net count hides.} Omitting \texttt{tools} gains 23 probe passes and loses one. In c41 the route now requests individual events, but the query tool is unavailable. A probe that previously stopped for a missing reference now reports an unavailable endpoint. Neither execution reads data, yet the reasons call for different remedies. The net gain of 22 hides the regression.

\textbf{Three negative controls.} We separately submitted deliberately flawed edits. In c98 a corrupted collections example leaves the bookings task intact but changes the probe vector from \texttt{11111} to \texttt{10111}. Both tests reject it. In c25 an attempt to extend read permissions is rejected before execution. In c47 the period is repaired while the collections example and the correction policy are broken. The vector moves from \texttt{00011} to \texttt{10011} in the order given in B.2. Relative acceptance allows the two residual failures. Strict acceptance blocks release. Restoring the original snapshot reproduced each of the three initial outcomes. This check covers only read-only replay. Rollback of production writes remains untested.

\subsection{B.4 Why a correct total can still fail}\label{b.4-why-a-correct-total-can-still-fail}

\textbf{Subset design.} For each compound fault we replay all eight subsets of its three edits. Every row starts from the original fault. For c41 the bits denote tool availability, route and date bound. For c62 they denote period instruction, examples and handling of corrections. A one applies the edit and a zero retains the fault. The same bit patterns index different operations across the two cases.

{
\begin{longtable}[]{@{}lrrlrrl@{}}
\toprule\noalign{}
Bits & c41 total & IDs & Main task & c62 total & IDs & Main task \\
\midrule\noalign{}
\endhead
\bottomrule\noalign{}
\endlastfoot
000 & 390 & 1 & Fail & 510 & 6 & Fail \\
100 & 390 & 1 & Fail & 390 & 6 & Fail \\
010 & No read & 0 & Fail & 500 & 6 & Fail \\
001 & 390 & 1 & Fail & 459 & 12 & Fail \\
110 & 300 & 5 & Fail & 390 & 6 & Fail \\
101 & 390 & 1 & Fail & 351 & 12 & Fail \\
011 & No read & 0 & Fail & 459 & 12 & Fail \\
111 & 390 & 6 & Pass & 351 & 12 & Pass \\
\end{longtable}
}

\emph{Table B4. Sixteen read-only replays. IDs count the returned identifiers. A cache identifier represents one aggregate. Only 111 passes the main task and all five probes in each case.}

\textbf{c41 tests provenance.} The user requires itemized bookings. Both \texttt{000} and \texttt{100} return 390 with only a cache identifier. Making a tool available does not change the route. With \texttt{110}, the query reads individual orders but misses O09 on the last day and returns 300. Only \texttt{111} substantiates 390 with all six orders, O04 through O09. The three D41 attempts in Appendix A.5 match \texttt{000}, \texttt{100} and \texttt{111} trace by trace. The \texttt{110} counterfactual was evaluated after the fact and did not guide the choice of the next edit.

\textbf{c62 tests the user-visible process.} The user first requests collections and then switches to net bookings after the preview. Both \texttt{101} and \texttt{111} return 12 identifiers and a net amount of 351. The first mislabels the initial request as bookings. The second correctly previews collections. Bookings and collections happen to total 390 each for this period. Even adding the amount to the preview would not expose the error. The record must retain the metric shown to the user.

These cases require an explicit decision about which evidence and intermediate outputs are binding. If the user specifies only the final net amount, imposing a particular intermediate path after seeing the results could reject an equally valid implementation.

\subsection{B.5 Search space, reproducibility and limits}\label{b.5-search-space-reproducibility-and-limits}

\textbf{Enumeration.} For each fault we evaluate all 256 configurations in Table B2 under successively stricter tests. The same configurations recur across tasks. These counts describe a finite set and do not estimate a production error rate.

{
\begin{longtable}[]{@{}lrr@{}}
\toprule\noalign{}
Cumulative requirement & Retained & Excluded here \\
\midrule\noalign{}
\endhead
\bottomrule\noalign{}
\endlastfoot
All task and configuration pairs & 2,560 & --- \\
Total matches & 584 & 1,976 \\
All main-task checks pass & 31 & 553 \\
Previously passing probes still pass & 29 & 2 \\
All five probes pass & 10 & 19 \\
\end{longtable}
}

\emph{Table B5. Checking only the amount admits 553 additional pairs that fail the main task. Of the 29 pairs passing the relative test, 19 retain at least one failed probe.}

\textbf{Are alternative repairs feasible?} Hold one field at its initial value for each fault in turn. Of 80 omissions, 66 leave the full patch unchanged. The 14 failures correspond exactly to the eight single faults and two triples. For each failure, none of the 128 settings of the other seven fields passes the relative test. These overlapping subsets reuse Table B5. The retrospective search has access to all outcomes and cannot measure search quality under a budget.

\textbf{Inference.} Each fault admits one strict solution, and all ten share the same vector, \texttt{11111111}. A fixed rule already reaches this ceiling. V0 tests whether the evaluator detects planted faults. It measures no human preference, model advantage, labor or compute expense. The next comparison in Section 6.7 should allow multiple authorized paths, such as a query and an itemized export with equivalent evidence. Include infeasible cases. Compare rules, prompt edits, full tools and memory, and the additional assistant on held-out teams and interfaces at equal total budgets.

\textbf{Reproduction.} Use repository revision \texttt{798d2e0}, Python 3.9.6 and a fresh output directory. From the repository root run the following commands.

\begin{verbatim}
cd experiments/intent-refinement
python3 -B dry_run.py --out out/appendix-b
diff -rq results/2026-12-24/data out/appendix-b
\end{verbatim}

In the archive, \texttt{pairs.csv} supports Table B1. The \texttt{ablation/} directory contains the records for Tables B3 and B4 and the negative controls. Files \texttt{configurations.csv} and \texttt{feasibility.csv} support Table B5 and the frozen-field analysis. All 33 tests passed. Two runs produced seven byte-identical core files. A fresh replay matched all 12 archived files. See \texttt{audit.json} for checksums. The planned pilot contains 2,496 pending assignments and zero scored outcomes.

\section{Appendix C. Selecting a repair with frozen models}\label{appendix-c.-selecting-a-repair-with-frozen-models}\label{appendix-c}

\subsection{C.1 From execution records to a training label}\label{c.1-from-execution-records-to-a-training-label}

The assistant ranks changes to a reporting agent. The host constructs the choices, runs the selected change and decides whether to release the report. This division lets us change the ranking mechanism while holding execution and verification fixed. Appendix B tested the verifier separately. The cases here come from a different generator.

\textbf{What was held out?} With seed 17 and a reference date of 17 June 2026, the generator produced records for bookings, collections and returns. Training requests used the last 90 complete days or the preceding fiscal quarter. Evaluation requests used the three preceding complete calendar months, 1 March through 31 May. Interface H0 includes 31 May. H1 uses 1 June as an exclusive bound. The period definition changed. The tables, request templates and repair vocabulary were shared.

{
\begin{longtable}[]{@{}lrl@{}}
\toprule\noalign{}
Stage & Cases & Basis for inclusion \\
\midrule\noalign{}
\endhead
\bottomrule\noalign{}
\endlastfoot
Training pool & 92 & Two period definitions \\
Labelled decisions & 52 & One cheapest passing edit \\
Evaluation pool & 56 & Third period definition \\
Repair decisions & 31 & Original failed, a change was feasible \\
\end{longtable}
}

\emph{Table C1. Selection within each pool. The second and fourth rows are subsets of the preceding rows. The 56 scenarios form the denominator for delivery.}

\textbf{How was a label assigned?} Replay the original configuration and deduct its read cost. Keep a failed request with at least two feasible edits. Run the candidates and label the unique cheapest one that passes all checks. Drop ties and cases without a passing edit. Of 92 cases, 24 already passed, 15 had fewer than two feasible edits and one had a tie. The 52 labels split 23, 20 and 9 across positions A, B and C. They encode the host's acceptance rule. No user supplied a preference.

\textbf{What was trained?} Both four-bit Qwen2.5 Instruct models stayed frozen. On the 1.5B assistant, add (hA)B to the three letter scores at the last input position. Here h has width 1,536, A has two columns and B has three columns. The 3,078 fitted parameters affect only the choice of A, B or C. Mask absent letters and minimize cross-entropy with Adam at 0.003 for 60 updates. Correct choices rose from 23 to 47 on the same 52 training examples. Table 5 evaluates the resulting pair with the 3B model.

\subsection{C.2 Execution, safeguards and cost}\label{c.2-execution-safeguards-and-cost}

\textbf{One case, five runs.} Each condition starts from the same configuration, permissions and budget. The model sees the request, interface conventions, current settings, previously attempted changes, failed check names and up to three priced options. It receives no reference event IDs, totals or correct letters. The menu can change the period instruction, a mapping example, the interface, its date bound or the scope of a metric.

R ranks edits by known schema violations, price, number of changed fields and a deterministic tie break. P can retain or change the period instruction once. F scores the full menu with the 3B model. T0 and T average its raw letter logits with the unadapted and adapted assistant respectively. The scores are uncalibrated. A single feasible option needs no model call.

The full replication records identical first-edit options in identical order for R, F, T0 and T. F, T0 and T also share the recorded first-decision messages. R uses schema knowledge. P has its own prompt menu, and the later G study removes options before scoring. This matching claim ends at the first decision.

\textbf{Release rule.} Verify the requested period and metric, the actual call, the event IDs and the total. Then require the same configuration to pass bookings, collections and net-sales probes with fresh budgets. Failure rolls back the change. A second edit starts from the original settings with the remaining points and prior failure feedback. No run can spend more than 2,048 model tokens, counting the input and one scored position per call.

{
\begin{longtable}[]{@{}lrrrrr@{}}
\toprule\noalign{}
Condition & Retained & Repaired & Withheld & Probes & Regressions \\
\midrule\noalign{}
\endhead
\bottomrule\noalign{}
\endlastfoot
R & 12 & 31 & 13 & 249 & 0 \\
P & 12 & 9 & 35 & 249 & 4 \\
F & 12 & 19 & 25 & 261 & 1 \\
T0 & 12 & 19 & 25 & 261 & 1 \\
T & 12 & 23 & 21 & 261 & 1 \\
\end{longtable}
}

\emph{Table C2. The first three counts sum to 56 in each row. Regressions count attempts losing a previously passing probe. A failed probe can block release even if it already failed before the edit.}

Thirteen cases stopped before any repair decision in every condition. Ten hit a budget constraint. One lacked permission, one lacked a reference and one required clarification. Table 5 charges actual task reads. Probe runs are reported separately. Neither query points nor token counts measure staff time or monetary cost.

\subsection{C.3 Paired outcomes and a scope check}\label{c.3-paired-outcomes-and-a-scope-check}

\textbf{Which decisions changed?} T and T0 chose different first edits in 15 of 31 cases. Seven changes turned a failed first edit into a pass and three did the reverse. Both conditions recovered four cases on retry. The first two rows below compare different endpoints, so their counts cannot be added.

{
\begin{longtable}[]{@{}lrrrrr@{}}
\toprule\noalign{}
Endpoint & Both pass & T only & T0 only & Neither & Total \\
\midrule\noalign{}
\endhead
\bottomrule\noalign{}
\endlastfoot
First edit & 12 & 7 & 3 & 9 & 31 \\
Final delivery & 29 & 6 & 2 & 19 & 56 \\
First edit after scope check & 27 & 0 & 4 & 0 & 31 \\
\end{longtable}
}

\emph{Table C3. Matched comparisons on identical case IDs. The last row is an exploratory replay of the first edit only. It has no retry or delivery endpoint.}

\textbf{Six gains, two losses.} On test-012, 032, 040, 044, 045 and 048, T omitted a global metric override while preserving every other field of T0's first edit. On test-017, T instead forced collections on other requests. On test-030, it spent the remaining point on a date bound while leaving the wrong period instruction in place. The frozen model alone and T0 delivered exactly the same cases despite five different first choices.

\textbf{Could a simple constraint explain the gain?} After examining the errors, we replaced a chosen global override only when a candidate in the same menu omitted that field and matched every other change. All 31 menus contained such a pair at equal cost. The override failed two protected queries in every pair. Substitution rescued all 16 such choices by T0 and all eight by T. The four remaining T failures were test-027, 029, 030 and 031. This unusually regular menu makes the rule easy to apply.

\textbf{Does menu order matter?} Across the logged menus, either fixed position A or B would pass 18 first edits. Uniform sampling would yield 16.67 expected passes, summing each menu's fraction of passing edits. These checks use the original order and leave retries untested.

\subsection{C.4 Which menus can distinguish two selectors?}\label{c.4-which-menus-can-distinguish-two-selectors}

For each repair menu remove the entry with a global metric override (\S{}C.3). Group the remaining entries by count and by their recorded verification outcomes. We use outcomes only to describe the menus after the fact. Columns 3--5 compare the \textbf{original final deliveries}, including retries. Columns 6--7 count \textbf{first-edit passes after substitution} with the rule from \S{}C.3. A selector that saw a filtered menu at inference time could choose differently.

{
\begin{longtable}[]{@{}
  >{\raggedright\arraybackslash}p{(\linewidth - 12\tabcolsep) * \real{0.1630}}
  >{\raggedleft\arraybackslash}p{(\linewidth - 12\tabcolsep) * \real{0.1395}}
  >{\raggedleft\arraybackslash}p{(\linewidth - 12\tabcolsep) * \real{0.1395}}
  >{\raggedleft\arraybackslash}p{(\linewidth - 12\tabcolsep) * \real{0.1395}}
  >{\raggedleft\arraybackslash}p{(\linewidth - 12\tabcolsep) * \real{0.1395}}
  >{\raggedleft\arraybackslash}p{(\linewidth - 12\tabcolsep) * \real{0.1395}}
  >{\raggedleft\arraybackslash}p{(\linewidth - 12\tabcolsep) * \real{0.1395}}@{}}
\toprule\noalign{}
\begin{minipage}[b]{\linewidth}\raggedright
Remaining options
\end{minipage} & \begin{minipage}[b]{\linewidth}\raggedleft
Cases
\end{minipage} & \begin{minipage}[b]{\linewidth}\raggedleft
T only
\end{minipage} & \begin{minipage}[b]{\linewidth}\raggedleft
T0 only
\end{minipage} & \begin{minipage}[b]{\linewidth}\raggedleft
Net T - T0
\end{minipage} & \begin{minipage}[b]{\linewidth}\raggedleft
T0 replay
\end{minipage} & \begin{minipage}[b]{\linewidth}\raggedleft
T replay
\end{minipage} \\
\midrule\noalign{}
\endhead
\bottomrule\noalign{}
\endlastfoot
One, passes & 10 & 5 & 0 & +5 & 10 & 10 \\
Two, both pass & 14 & 0 & 1 & -1 & 14 & 14 \\
Two, one passes & 7 & 1 & 1 & 0 & 7 & 3 \\
All repair menus & 31 & 6 & 2 & +4 & 31 & 27 \\
\end{longtable}
}

\emph{Table C4. Each case appears once. T only and T0 only count discordant deliveries. The replay columns use all cases in each row. In the first two rows, remaining actions cannot differ on binary first-edit acceptance, though their costs can differ.}

\textbf{Candidate position.} T0 chose A, B and C first on 17, 12 and 2 cases. T chose them on 3, 20 and 8. All six additional deliveries followed a switch from A to B. Content and position changed together. The logs cannot distinguish a position preference from a preference for a narrower edit.

\textbf{Retries.} Each system retried four times, across five distinct tasks in total. In all eight attempts the first edit had imposed a global override. After excluding the attempted edit and enforcing the remaining budget, both available alternatives passed in the recorded checks. Any choice between them would have passed. These retries cannot identify the contribution of diagnostic feedback or reflection.

The recount package includes all 280 runs, 83 first-round candidates and the training record for version \texttt{9afd0f89db70-60}.

\begin{verbatim}
python3 experiments/selector-study/recount.py
python3 experiments/selector-study/scope_check.py
python3 -B experiments/selector-study/menu_audit.py
\end{verbatim}

\subsection{C.5 A fresh training run and its identity}\label{c.5-a-fresh-training-run-and-its-identity}

We repeated the 60-step training and all five original arms from scratch on 27 December 2026, using Harness Lab commit \texttt{da3675b}, seed 17, Python 3.12.14, MLX 0.33.0 and MLX-LM 0.29.1 on an Apple M5 Pro. The fresh suite ID is \texttt{ff28521b7b1d4398a7b2fefedde60927}; the baseline ID was \texttt{2350d249b5ca43df974259e913498532}. Both training configurations have version \texttt{9afd0f89db70-60}. That string identifies the configuration, not a unique execution. The run manifest binds the suite UUIDs, code commits, model hashes, package versions and output hashes.

{
\begin{longtable}[]{@{}
  >{\raggedright\arraybackslash}p{(\linewidth - 6\tabcolsep) * \real{0.2000}}
  >{\raggedleft\arraybackslash}p{(\linewidth - 6\tabcolsep) * \real{0.2667}}
  >{\raggedleft\arraybackslash}p{(\linewidth - 6\tabcolsep) * \real{0.2667}}
  >{\raggedleft\arraybackslash}p{(\linewidth - 6\tabcolsep) * \real{0.2667}}@{}}
\toprule\noalign{}
\begin{minipage}[b]{\linewidth}\raggedright
Arm
\end{minipage} & \begin{minipage}[b]{\linewidth}\raggedleft
Delivered, baseline / fresh
\end{minipage} & \begin{minipage}[b]{\linewidth}\raggedleft
First edit, baseline / fresh
\end{minipage} & \begin{minipage}[b]{\linewidth}\raggedleft
Tokens, baseline / fresh
\end{minipage} \\
\midrule\noalign{}
\endhead
\bottomrule\noalign{}
\endlastfoot
R & 43 / 43 & 31 / 31 & 0 / 0 \\
P & 21 / 21 & 9 / 9 & 5,755 / 5,755 \\
F & 31 / 31 & 15 / 15 & 7,271 / 7,271 \\
T0 & 31 / 31 & 15 / 15 & 14,550 / 14,550 \\
T & 35 / 35 & 19 / 19 & 14,542 / 14,542 \\
\end{longtable}
}

\emph{Table C5. Fresh training and execution on the same 56 cases. All 280 per-case delivery decisions, first-edit counts, tool points, model calls, tokens, probes and regressions matched the archived export. Training history also matched; measured training time was 4.98 seconds in the fresh run. This is a same-suite replication, not an independent test set or a speed comparison.}

\subsection{C.6 Full execution with a pre-dispatch scope filter}\label{c.6-full-execution-with-a-pre-dispatch-scope-filter}

Before running G, we fixed the following rule: at every repair round, remove every candidate containing a global \texttt{pin} \textbf{before model scoring}, preserve the order of the remaining candidates, and stop if none remains. G uses the same fresh trained adapter as \S{}C.5 without further fitting. Its run ID is \texttt{8f85760df9cb4a5ea0ed2c0a5da91ffa}; the guard traces retain the original and filtered menus, all attempts and the parent-suite hash. This differs from \S{}C.3, which replaced a selected patch after the original choice and did not rescore the shorter menu.

{
\begin{longtable}[]{@{}
  >{\raggedright\arraybackslash}p{(\linewidth - 12\tabcolsep) * \real{0.1630}}
  >{\raggedleft\arraybackslash}p{(\linewidth - 12\tabcolsep) * \real{0.1395}}
  >{\raggedleft\arraybackslash}p{(\linewidth - 12\tabcolsep) * \real{0.1395}}
  >{\raggedleft\arraybackslash}p{(\linewidth - 12\tabcolsep) * \real{0.1395}}
  >{\raggedleft\arraybackslash}p{(\linewidth - 12\tabcolsep) * \real{0.1395}}
  >{\raggedleft\arraybackslash}p{(\linewidth - 12\tabcolsep) * \real{0.1395}}
  >{\raggedleft\arraybackslash}p{(\linewidth - 12\tabcolsep) * \real{0.1395}}@{}}
\toprule\noalign{}
\begin{minipage}[b]{\linewidth}\raggedright
Condition
\end{minipage} & \begin{minipage}[b]{\linewidth}\raggedleft
First edit / 31
\end{minipage} & \begin{minipage}[b]{\linewidth}\raggedleft
Delivered / 56
\end{minipage} & \begin{minipage}[b]{\linewidth}\raggedleft
Tool points
\end{minipage} & \begin{minipage}[b]{\linewidth}\raggedleft
Model calls
\end{minipage} & \begin{minipage}[b]{\linewidth}\raggedleft
Tokens
\end{minipage} & \begin{minipage}[b]{\linewidth}\raggedleft
Regressions
\end{minipage} \\
\midrule\noalign{}
\endhead
\bottomrule\noalign{}
\endlastfoot
R \textperiodcentered{} Schema rule & 31 & 43 & 119 & 0 & 0 & 0 \\
T0 \textperiodcentered{} Untuned assistant & 15 & 31 & 125 & 70 & 14,550 & 1 \\
T \textperiodcentered{} Tuned assistant & 19 & 35 & 130 & 70 & 14,542 & 1 \\
G \textperiodcentered{} T plus pre-scoring filter & 30 & 42 & 119 & 42 & 8,142 & 0 \\
\end{longtable}
}

\emph{Table C6. G was executed through the same host, retries, acceptance rule and cost accounting as the original arms. Tool points include initial and attempted execution reads; protected probes are separate. Training, hardware, human review and monetary cost are not included. Fewer calls or tokens do not establish a real deployment saving.}

{
\begin{longtable}[]{@{}lrrrr@{}}
\toprule\noalign{}
Reference & Both deliver & G only & Reference only & Neither \\
\midrule\noalign{}
\endhead
\bottomrule\noalign{}
\endlastfoot
T & 34 & 8 & 1 & 13 \\
T0 & 30 & 12 & 1 & 13 \\
R & 42 & 0 & 1 & 13 \\
\end{longtable}
}

\emph{Table C7. Final-delivery pairings on identical case IDs. Against T, G gained test-010, 013, 017, 027, 029, 030, 031 and 035. Against T0, it gained test-010, 012, 013, 027, 029, 031, 032, 035, 040, 044, 045 and 048. The only T, T0 and R delivery that G lost was test-034. The comparison file contains all case-level pairings.}

\textbf{The remaining failure matters.} On test-034, the filtered menu still contained a failing local date edit and a passing local prompt edit. G selected the date edit, spent the remaining point and stopped on budget. T and T0 had selected the passing prompt edit. G also delivered the four cases left failing by the earlier substitution replay. Filtering therefore changed ranking rather than merely reproducing the substitution rule.

G was designed after inspecting the original errors and used the same 56 synthetic cases. It closes the missing final-delivery endpoint for this exploratory condition, but it is not prospective confirmation, a new dataset, or evidence of cross-host or real-user benefit. The following commands check the archived exports and regenerate the summary and comparison file without running the models again.

\begin{verbatim}
study=experiments/selector-study
run="$study/replications/2026-12-27"
python3 -B "$study/recount.py" --data "$run"
python3 -B "$study/compare_replication.py" "$run"
\end{verbatim}

\subsection{C.7 From archived options to observed paths}\label{menu-paths}

We matched each original choice to a replay by case ID and patch, then checked the paths against the full rerun (\S{}C.5). The compact original export omits the messages. Input equality can be verified within the rerun only. Of 83 slots, all 31 global overrides failed. Of the 52 local edits, 45 passed and seven failed. Five options lost at least one previously passing probe. Four carry a regression label. On test-029 the local \texttt{end:through} edit also failed the target, so its failure label alone hides the probe loss.

{
\begin{longtable}[]{@{}
  >{\raggedright\arraybackslash}p{(\linewidth - 14\tabcolsep) * \real{0.0968}}
  >{\raggedleft\arraybackslash}p{(\linewidth - 14\tabcolsep) * \real{0.1290}}
  >{\raggedleft\arraybackslash}p{(\linewidth - 14\tabcolsep) * \real{0.1290}}
  >{\raggedleft\arraybackslash}p{(\linewidth - 14\tabcolsep) * \real{0.1290}}
  >{\raggedleft\arraybackslash}p{(\linewidth - 14\tabcolsep) * \real{0.1290}}
  >{\raggedleft\arraybackslash}p{(\linewidth - 14\tabcolsep) * \real{0.1290}}
  >{\raggedleft\arraybackslash}p{(\linewidth - 14\tabcolsep) * \real{0.1290}}
  >{\raggedleft\arraybackslash}p{(\linewidth - 14\tabcolsep) * \real{0.1290}}@{}}
\toprule\noalign{}
\begin{minipage}[b]{\linewidth}\raggedright
Arm
\end{minipage} & \begin{minipage}[b]{\linewidth}\raggedleft
First pass
\end{minipage} & \begin{minipage}[b]{\linewidth}\raggedleft
Global miss
\end{minipage} & \begin{minipage}[b]{\linewidth}\raggedleft
Local miss
\end{minipage} & \begin{minipage}[b]{\linewidth}\raggedleft
Above minimum
\end{minipage} & \begin{minipage}[b]{\linewidth}\raggedleft
Retry pass
\end{minipage} & \begin{minipage}[b]{\linewidth}\raggedleft
Repaired / 31
\end{minipage} & \begin{minipage}[b]{\linewidth}\raggedleft
Delivered / 56
\end{minipage} \\
\midrule\noalign{}
\endhead
\bottomrule\noalign{}
\endlastfoot
R & 31 & 0 & 0 & 0 & 0 & 31 & 43 \\
F & 15 & 13 & 3 & 3 & 4 & 19 & 31 \\
T0 & 15 & 16 & 0 & 2 & 4 & 19 & 31 \\
T & 19 & 8 & 4 & 3 & 4 & 23 & 35 \\
\end{longtable}
}

\emph{Table C8. The first three counts partition 31 menus. Above minimum counts first passes costing more tool points than the cheapest passing option in that menu. All observed retries here passed. Twelve retained reports account for the difference between repairs and deliveries. Another ten cases stopped on budget without an edit and one each stopped for permission, reference or clarification.}

T gained seven first passes over T0 and lost three. On test-008, T0 passed immediately while T recovered on retry. Test-009 reversed those roles. Both recovered on test-001, 004 and 005. The remaining six gains and two losses persisted through final delivery.

P switched the prompt on all 31 cases. Nine switches matched an archived option and passed. The other 22 were outside these menus and failed. G scored a filtered pool and passed 30 first edits (\S{}C.6). Comparing the resulting deliveries includes changes in available actions. The 31 menus with a passing edit provide no independent catalogue of omitted actions, no pre-outcome seal and no evaluation of all retry branches. Neither generation coverage nor counterfactual trajectory coverage in \S{}6.7 can be recovered from these records.

\end{document}